%% file: arxiv.tex
\documentclass[10pt,twocolumn,letterpaper]{article}

\newcommand{\ProjectURL}{https://scoutnvs.github.io/}
\newcommand{\AuthorList}{%
  Youngrae Kim$^{1,2*}$\qquad Srinivas Kaza$^{2*}$\qquad
  Stephen Lombardi$^{2}$\qquad Tiancheng Sun$^{2}$\\[2pt]
  Kathryn Heal$^{2}$\qquad C.-C. Jay Kuo$^{1}$\qquad
  Peter Anthony Beerel$^{1}$\qquad Xuan Luo$^{2}$}
\newcommand{\Affiliations}{%
  $^{1}$University of Southern California\qquad
  $^{2}$Google}

\ifdefined\pdfminorversion\pdfminorversion=7\fi
\usepackage[pagenumbers]{cvpr}
\usepackage{microtype,graphicx,amsmath,amssymb,booktabs}
\usepackage{multirow,makecell,array,xcolor,colortbl,pifont,wrapfig}
\providecommand{\na}{--}
\providecommand{\oom}{\textcolor{gray}{OOM}}

\providecommand{\second}[1]{\underline{#1}}
\definecolor{cvprblue}{rgb}{0.21,0.49,0.74}
\usepackage[pagebackref,breaklinks,colorlinks,allcolors=cvprblue]{hyperref}
\AtEndPreamble{%
  \crefname{appendix}{Sec.}{Secs.}
  \crefname{subappendix}{Sec.}{Secs.}
}
\def\confName{CVPR}
\def\confYear{2027}
\title{ScoutNVS: Learning Where to Look for Long-Context Real-Time View Synthesis}
\hypersetup{pdftitle={\thetitle},
  pdfauthor={Youngrae Kim, Srinivas Kaza, Stephen Lombardi, Tiancheng Sun, Kathryn Heal, C.-C. Jay Kuo, Peter Anthony Beerel, Xuan Luo}}
\author{%
  \AuthorList\\[5pt]
  {\normalsize\Affiliations}%
  \ifdefempty{\ProjectURL}{}{\\[3pt]{\normalsize
  {Project Page:}~\href{\ProjectURL}{\ProjectURL}}}%
}
\makeatletter
\patchcmd{\@maketitle}{\vskip .375in}{\vskip 10pt}{}{}
\patchcmd{\@maketitle}{\vspace*{24pt}}{\vspace*{12pt}}{}{}
\makeatother

\begin{document}
\twocolumn[{%
\renewcommand\twocolumn[1][]{#1}%
\maketitle
\vspace{-1.1em}
{\centering
  \captionsetup{type=figure}
  \includegraphics[width=\textwidth]{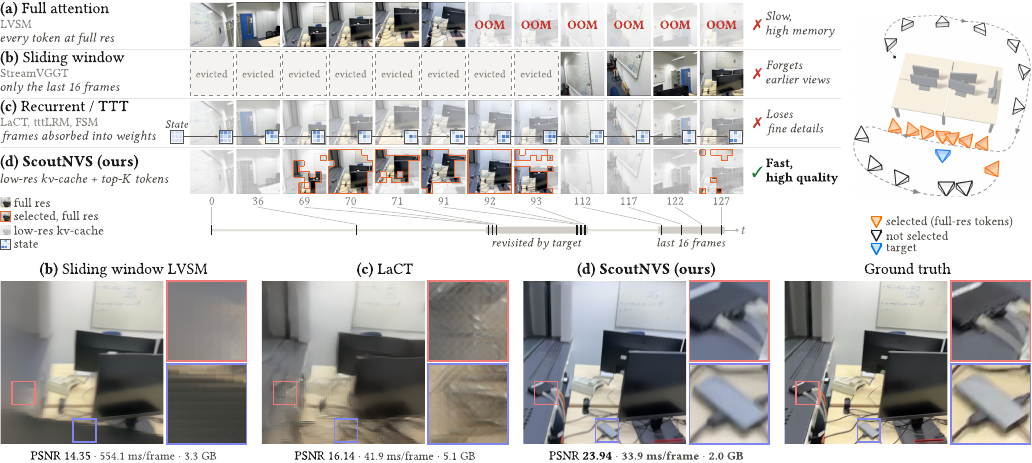}
\captionof{figure}{\textbf{Learning where to look for long-context view synthesis.}
After 128 frames, the target camera (blue) revisits regions observed in frames 69--71 and 91--93 (orange).
(a) Full attention runs out of memory, (b) a 16-frame sliding window has evicted these frames, and (c) a recurrent or test-time-training state cannot recall fine details.
(d) ScoutNVS finds the tokens the target needs in a low-resolution cache of every frame and reads only those at full resolution.
It is 9.6\,dB and 7.8\,dB better in PSNR than (b) and (c) and runs in near real time.}
  \label{fig:teaser}
\par}
\vspace{0.6em}
}]

\begingroup
  \renewcommand{\thefootnote}{\ensuremath{*}}
  \footnotetext[1]{\,Equal contribution.}
\endgroup
\input{sec/0_abstract}
\input{sec/1_intro}

\input{sec/2_prior_works}
\input{sec/4_method}
\input{sec/5_results}

\input{sec/6_conclusion}

\section*{Acknowledgments}
We thank Michael Broxton for his support of this work.

{\small\linespread{0.948}\selectfont

}

\clearpage
\maketitlesupplementary

\appendix
\setcounter{equation}{0}
\renewcommand{\theHequation}{supp.\arabic{equation}}
\counterwithin{table}{section}
\counterwithin{figure}{section}

\section{Further Results}
\label{sec:supp_results}

All tables follow the notation of \cref{tab:long_nvs_last}: $^\dagger$ marks an offline method adapted to the online setting with chunk-causal attention or fast-weight updates, \oom{} means out of memory on one 80\,GB GPU, and \textbf{bold} and \underline{underlined} mark the best and second-best results.

\begin{table}[b]
\centering
\caption{\textbf{ScoutNVS on our long-context benchmark.}
To facilitate future comparisons, we report every dataset, protocol, and setting that we evaluate (\cref{sec:supp_protocol}).
The protocols are those of \cref{tab:long_nvs_last} (next frame), \cref{tab:long_nvs_middle} (held-out), \cref{tab:frame_spacing_scannetpp} (fixed target), and \cref{tab:first_chunk_recall} (long-range recall), and \cref{tab:supp_heldout_re10k_dl3dv,tab:supp_stride_re10k_dl3dv} extend the held-out and fixed-target settings to RealEstate10K and DL3DV, and \cref{tab:supp_scannet_long} the next-frame setting to longer streams on ScanNet v2.
Scenes: number of test scenes.}
\label{tab:supp_benchmark}
\setlength{\tabcolsep}{4pt}
\setlength{\aboverulesep}{0pt}
\setlength{\belowrulesep}{0pt}
\renewcommand{\arraystretch}{1.2}
\resizebox{\linewidth}{!}{%
\begin{tabular}{llcc ccc}
\toprule
Dataset & Protocol & Scenes & Setting & PSNR$\uparrow$ & SSIM$\uparrow$ & LPIPS$\downarrow$ \\
\midrule
\multirow{7}{*}{RealEstate10K} & \multirow{2}{*}{Next frame} & \multirow{2}{*}{2551}
  & $N{=}64$  & 36.36 & 0.973 & 0.054 \\
& & & $N{=}128$ & 35.21 & 0.966 & 0.067 \\
\cmidrule(lr){2-7}
& \multirow{2}{*}{Held-out} & \multirow{2}{*}{2551}
  & $N{=}64$  & 38.20 & 0.979 & 0.048 \\
& & & $N{=}128$ & 37.27 & 0.975 & 0.052 \\
\cmidrule(lr){2-7}
& \multirow{3}{*}{Fixed target} & \multirow{3}{*}{2551}
  & Stride ${\times}8$ & 26.49 & 0.880 & 0.162 \\
& & & Stride ${\times}2$ & 33.23 & 0.952 & 0.086 \\
& & & Stride ${\times}1$ & 35.21 & 0.966 & 0.067 \\
\midrule
\multirow{7}{*}{DL3DV} & \multirow{2}{*}{Next frame} & \multirow{2}{*}{140}
  & $N{=}64$  & 23.86 & 0.774 & 0.222 \\
& & & $N{=}128$ & 26.90 & 0.846 & 0.159 \\
\cmidrule(lr){2-7}
& \multirow{2}{*}{Held-out} & \multirow{2}{*}{140}
  & $N{=}64$  & 26.33 & 0.830 & 0.165 \\
& & & $N{=}128$ & 25.91 & 0.815 & 0.180 \\
\cmidrule(lr){2-7}
& \multirow{3}{*}{Fixed target} & \multirow{3}{*}{140}
  & Stride ${\times}8$ & 19.22 & 0.597 & 0.423 \\
& & & Stride ${\times}2$ & 24.09 & 0.767 & 0.234 \\
& & & Stride ${\times}1$ & 26.90 & 0.846 & 0.159 \\
\midrule
\multirow{12}{*}{ScanNet++} & \multirow{3}{*}{Next frame}
  & 49 & $N{=}256$  & 23.72 & 0.878 & 0.200 \\
& & 35 & $N{=}512$  & 23.71 & 0.873 & 0.219 \\
& & 6  & $N{=}1024$ & 25.08 & 0.859 & 0.216 \\
\cmidrule(lr){2-7}
& \multirow{3}{*}{Held-out}
  & 49 & $N{=}256$  & 26.35 & 0.924 & 0.162 \\
& & 35 & $N{=}512$  & 25.90 & 0.906 & 0.176 \\
& & 6  & $N{=}1024$ & 24.71 & 0.880 & 0.218 \\
\cmidrule(lr){2-7}
& \multirow{3}{*}{Fixed target} & \multirow{3}{*}{50}
  & Stride ${\times}8$ & 17.10 & 0.745 & 0.441 \\
& & & Stride ${\times}2$ & 20.67 & 0.832 & 0.289 \\
& & & Stride ${\times}1$ & 23.35 & 0.886 & 0.211 \\
\cmidrule(lr){2-7}
& \multirow{3}{*}{Long-range recall}
  & 50 & $N{=}16$  & 30.92 & 0.935 & 0.124 \\
& & 50 & $N{=}64$  & 30.76 & 0.936 & 0.123 \\
& & 49 & $N{=}256$ & 30.18 & 0.935 & 0.126 \\
\midrule
\multirow{3}{*}{ScanNet v2} & \multirow{3}{*}{Next frame}
  & 230 & $N{=}1024$ & 32.74 & 0.914 & 0.170 \\
& & 348 & $N{=}2048$ & 32.61 & 0.915 & 0.176 \\
& & 50  & $N{=}4096$ & 31.19 & 0.884 & 0.212 \\
\bottomrule
\end{tabular}%
}
\vspace{-3mm}
\end{table}

\subsection{Benchmark for Future Comparisons}
\label{sec:supp_benchmark}

\begin{figure*}[t]
  \centering
  \includegraphics[width=\textwidth]{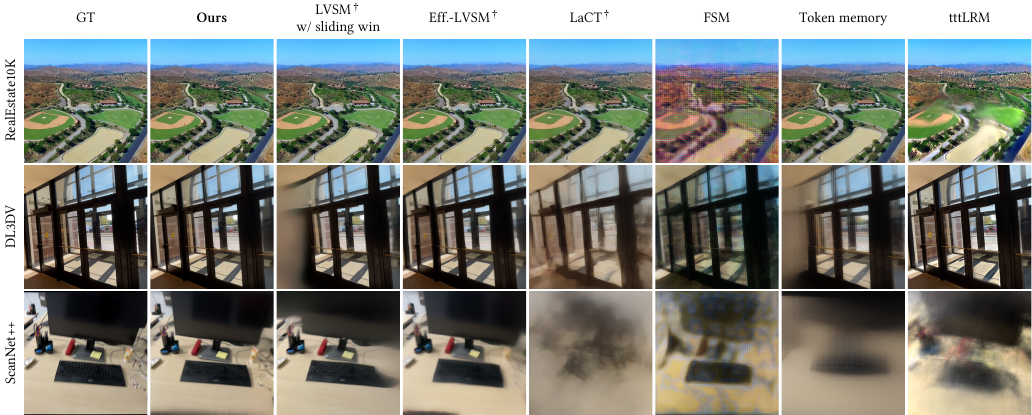}
  \caption{\textbf{Qualitative comparisons.}
  Next-frame renderings on RealEstate10K, DL3DV, and ScanNet++ (rows, $N{=}128$, $128$, and $256$) by the online methods and ScoutNVS, with the ground truth (columns).}
  \label{fig:supp_qual_benchmark}
\end{figure*}

To facilitate future comparisons, \cref{tab:supp_benchmark} reports ScoutNVS for every dataset, protocol, and setting that we evaluate, following the protocol of \cref{sec:supp_protocol}.
\Cref{fig:supp_qual_benchmark} compares next-frame renderings of the online methods on each dataset, with $N{=}128$ on RealEstate10K and DL3DV and $N{=}256$ on ScanNet++, as in \cref{fig:qualitative}.

\subsection{Quality--Latency Pareto Front}
\label{sec:supp_pareto}

\begin{figure}[t]
  \centering
  \includegraphics[width=\linewidth]{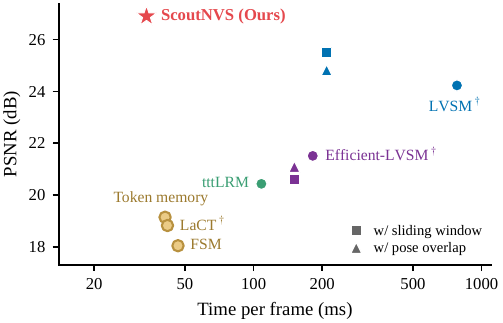}
  \caption{\textbf{Quality--latency Pareto front.}
  PSNR and time per frame on DL3DV with 128 frames, in the next-frame setting of \cref{tab:long_nvs_last}.
  ScoutNVS is the fastest and most accurate method.}
  \label{fig:supp_pareto}
\end{figure}

\Cref{fig:supp_pareto} plots PSNR against the latency (time per frame, \cref{sec:supp_metrics}) on DL3DV with 128 frames, in the next-frame setting of \cref{tab:long_nvs_last}.
We use this setting because it compares only online methods, so their time per frame is comparable.
ScoutNVS is both faster and more accurate than every baseline, establishing a new Pareto front.

\definecolor{groupbg}{HTML}{F5F5F5}
\providecommand{\first}{}\providecommand{\second}{}
\renewcommand{\first}[1]{\textbf{#1}}
\renewcommand{\second}[1]{\underline{#1}}

\begin{table}[t]
\centering
\caption{\textbf{Held-out frames on RealEstate10K and DL3DV.}
Setting of \cref{tab:long_nvs_middle}: eight evenly spaced frames of each $N$-frame sequence are held out and rendered from the other $N{-}8$.
Offline methods attend to all of these frames jointly, or only to the 8 with the most frustum overlap (w/ pose overlap); online methods observe them in order.
Latency: time per frame with 128 frames, as in \cref{tab:long_nvs_last}; offline methods re-encode all observed frames for every target.}
\label{tab:supp_heldout_re10k_dl3dv}
\setlength{\tabcolsep}{3pt}
\setlength{\aboverulesep}{0pt}
\setlength{\belowrulesep}{0pt}
\renewcommand{\arraystretch}{1.2}
\resizebox{\linewidth}{!}{%
\begin{tabular}{@{}c@{\hspace{4pt}}l ccc ccc c}
\toprule
& \multirow{2}{*}{Method} & \multicolumn{3}{c}{64 frames} & \multicolumn{3}{c}{128 frames} & Latency \\
\cmidrule(lr){3-5} \cmidrule(lr){6-8} \cmidrule(lr){9-9}
& & PSNR$\uparrow$ & SSIM$\uparrow$ & LPIPS$\downarrow$ & PSNR$\uparrow$ & SSIM$\uparrow$ & LPIPS$\downarrow$ & ms$\downarrow$ \\
\midrule
\rowcolor{groupbg}
\multicolumn{9}{@{}l}{\textit{RealEstate10K}} \\
\multirow{5}{*}{\rotatebox[origin=c]{90}{Offline}}
& LVSM
  & \second{36.27} & \second{0.969} & 0.059 & \second{35.79} & \second{0.967} & \second{0.060} & 40{,}097 \\
& \quad w/ pose overlap
  & 33.91 & 0.947 & 0.080 & 33.39 & 0.939 & 0.089 & 264 \\
& LagerNVS
  & 31.12 & 0.917 & 0.093 & 27.09 & 0.851 & 0.119 & 7{,}612 \\
& \quad w/ pose overlap
  & 28.34 & 0.870 & 0.137 & 27.60 & 0.855 & 0.150 & 175 \\
& LaCT
  & 33.56 & 0.940 & \second{0.055} & 32.87 & 0.932 & \second{0.060} & 3{,}092 \\
\cmidrule(lr){1-9}
\multirow{5}{*}{\rotatebox[origin=c]{90}{Online}}
& LaCT$^\dagger$
  & 24.43 & 0.785 & 0.166 & 19.94 & 0.676 & 0.309 & 41.9 \\
& FSM
  & 25.52 & 0.817 & 0.152 & 17.08 & 0.558 & 0.594 & 46.6 \\
& Token memory
  & 16.87 & 0.579 & 0.412 & 13.76 & 0.512 & 0.513 & \second{40.9} \\
& tttLRM
  & 28.93 & 0.915 & 0.124 & 25.86 & 0.870 & 0.179 & 108.2 \\
& \textbf{ScoutNVS (Ours)}
  & \first{38.20} & \first{0.979} & \first{0.048} & \first{37.27} & \first{0.975} & \first{0.052} & \first{33.9} \\
\midrule
\rowcolor{groupbg}
\multicolumn{9}{@{}l}{\textit{DL3DV}} \\
\multirow{5}{*}{\rotatebox[origin=c]{90}{Offline}}
& LVSM
  & \first{26.57} & \first{0.834} & \second{0.160} & \first{25.97} & \second{0.814} & \first{0.177} & 40{,}097 \\
& \quad w/ pose overlap
  & 25.50 & 0.801 & 0.192 & 24.66 & 0.773 & 0.220 & 264 \\
& LagerNVS
  & 21.43 & 0.625 & 0.275 & 19.55 & 0.549 & 0.329 & 7{,}612 \\
& \quad w/ pose overlap
  & 21.64 & 0.639 & 0.280 & 20.96 & 0.615 & 0.312 & 175 \\
& LaCT
  & 23.97 & 0.740 & \first{0.151} & 21.92 & 0.649 & 0.218 & 3{,}092 \\
\cmidrule(lr){1-9}
\multirow{5}{*}{\rotatebox[origin=c]{90}{Online}}
& LaCT$^\dagger$
  & 19.43 & 0.544 & 0.279 & 17.08 & 0.447 & 0.434 & 41.9 \\
& FSM
  & 20.34 & 0.588 & 0.259 & 17.04 & 0.434 & 0.541 & 46.6 \\
& Token memory
  & 14.33 & 0.370 & 0.503 & 13.43 & 0.350 & 0.542 & \second{40.9} \\
& tttLRM
  & 24.64 & 0.809 & 0.186 & 22.15 & 0.736 & 0.259 & 108.2 \\
& \textbf{ScoutNVS (Ours)}
  & \second{26.33} & \second{0.830} & 0.165 & \second{25.91} & \first{0.815} & \second{0.180} & \first{33.9} \\
\bottomrule
\end{tabular}%
}
\vspace{-3mm}
\end{table}

\definecolor{groupbg}{HTML}{F5F5F5}
\providecommand{\first}{}\providecommand{\second}{}
\renewcommand{\first}[1]{\textbf{#1}}
\renewcommand{\second}[1]{\underline{#1}}

\begin{table}[t]
\centering
\caption{\textbf{Fixed target, growing context on RealEstate10K and DL3DV.}
Setting of \cref{tab:frame_spacing_scannetpp}: the 128th frame of each sequence is rendered from the frames before it, sampled with stride 8, 2, or 1 (15, 63, or 127 frames) and observed in order.}
\label{tab:supp_stride_re10k_dl3dv}
\setlength{\tabcolsep}{3pt}
\setlength{\aboverulesep}{0pt}
\setlength{\belowrulesep}{0pt}
\renewcommand{\arraystretch}{1.2}
\resizebox{\linewidth}{!}{%
\begin{tabular}{l ccc ccc ccc}
\toprule
\multirow{2}{*}{Method} & \multicolumn{3}{c}{Stride ${\times}8$} & \multicolumn{3}{c}{Stride ${\times}2$} & \multicolumn{3}{c}{Stride ${\times}1$} \\
\cmidrule(lr){2-4} \cmidrule(lr){5-7} \cmidrule(lr){8-10}
& PSNR$\uparrow$ & SSIM$\uparrow$ & LPIPS$\downarrow$ & PSNR$\uparrow$ & SSIM$\uparrow$ & LPIPS$\downarrow$ & PSNR$\uparrow$ & SSIM$\uparrow$ & LPIPS$\downarrow$ \\
\midrule
\rowcolor{groupbg}
\multicolumn{10}{@{}l}{\textit{RealEstate10K}} \\
LVSM$^\dagger$
  & \second{25.63} & \second{0.861} & 0.173 & 30.56 & 0.916 & 0.115 & 28.77 & 0.876 & 0.159 \\
\quad w/ sliding window
  & 25.50 & 0.859 & 0.173 & \second{31.55} & \second{0.935} & 0.096 & \second{33.57} & \second{0.951} & \second{0.075} \\
\quad w/ pose overlap
  & 24.88 & 0.843 & 0.194 & 30.43 & 0.912 & 0.126 & 33.07 & 0.939 & 0.092 \\
LaCT$^\dagger$
  & 22.63 & 0.763 & 0.195 & 28.67 & 0.886 & 0.104 & 23.58 & 0.770 & 0.196 \\
FSM
  & 24.08 & 0.824 & \first{0.161} & 30.21 & 0.917 & \second{0.091} & 18.63 & 0.557 & 0.592 \\
Token memory
  & 21.28 & 0.706 & 0.218 & 27.20 & 0.849 & 0.111 & 29.11 & 0.880 & 0.089 \\
tttLRM
  & 25.06 & 0.860 & 0.171 & 26.36 & 0.880 & 0.153 & 21.74 & 0.797 & 0.248 \\
\textbf{ScoutNVS (Ours)}
  & \first{26.49} & \first{0.880} & \second{0.162} & \first{33.23} & \first{0.952} & \first{0.086} & \first{35.21} & \first{0.966} & \first{0.067} \\
\midrule
\rowcolor{groupbg}
\multicolumn{10}{@{}l}{\textit{DL3DV}} \\
LVSM$^\dagger$
  & 18.46 & 0.570 & 0.434 & \second{22.86} & 0.726 & 0.255 & 24.23 & 0.763 & 0.216 \\
\quad w/ sliding window
  & 17.28 & 0.536 & 0.489 & 22.70 & \second{0.730} & 0.256 & \second{25.51} & \second{0.813} & \second{0.177} \\
\quad w/ pose overlap
  & 18.05 & 0.552 & 0.460 & 22.10 & 0.696 & 0.294 & 24.82 & 0.787 & 0.211 \\
LaCT$^\dagger$
  & 16.49 & 0.455 & 0.404 & 20.11 & 0.600 & 0.257 & 18.82 & 0.524 & 0.351 \\
FSM
  & 18.03 & 0.531 & \first{0.339} & 22.18 & 0.699 & \first{0.205} & 18.04 & 0.473 & 0.539 \\
Token memory
  & 14.63 & 0.380 & 0.490 & 17.28 & 0.452 & 0.355 & 19.14 & 0.527 & 0.273 \\
tttLRM
  & \second{18.91} & \first{0.625} & \second{0.367} & 21.59 & 0.728 & 0.267 & 20.43 & 0.710 & 0.297 \\
\textbf{ScoutNVS (Ours)}
  & \first{19.22} & \second{0.597} & 0.423 & \first{24.09} & \first{0.767} & \second{0.234} & \first{26.90} & \first{0.846} & \first{0.159} \\
\bottomrule
\end{tabular}%
}
\vspace{-3mm}
\end{table}

\subsection{Held-Out Frames and Growing Context on RealEstate10K and DL3DV}
\label{sec:supp_re10k_dl3dv}

\Cref{tab:supp_heldout_re10k_dl3dv,tab:supp_stride_re10k_dl3dv} extend \cref{tab:long_nvs_middle,tab:frame_spacing_scannetpp} to RealEstate10K and DL3DV.
Their test sequences have 128 frames (\cref{sec:supp_protocol}), so the held-out setting uses the first $N$ frames of each sequence, with $N{=}64$ and $128$, and the fixed-target setting renders the 128th frame from every 8th, every 2nd, or every frame before it (stride 8, 2, or 1), as on ScanNet++ (\cref{sec:exp_long}).
In the held-out setting (\cref{tab:supp_heldout_re10k_dl3dv}), offline methods re-encode all observed frames jointly for every target, whereas ScoutNVS encodes each frame once, in order, as it arrives.
Even so, ScoutNVS outperforms every offline method on RealEstate10K, by more than 1.4\,dB in PSNR.
On DL3DV, LVSM is slightly better, but re-encoding the context for every target makes it more than 1{,}000$\times$ slower than ScoutNVS with 128 frames, and restricted to the 8 frames with the most frustum overlap, it falls behind ScoutNVS.
Among online methods, ScoutNVS is the best on both datasets, and its lead widens from 64 to 128 frames.
In the fixed-target setting (\cref{tab:supp_stride_re10k_dl3dv}), ScoutNVS has the highest PSNR at every stride on both datasets, and its margin is larger with 63 and 127 frames than with 15.
LaCT$^\dagger$, FSM, and tttLRM instead drop from stride 2 to stride 1 on both datasets.

\subsection{Token Selection under the Same Training Recipe}
\label{sec:supp_select_shared}

View dropout and PRoPE help a model generalize to long contexts (\cref{sec:long_streams}), and the baselines in \cref{tab:long_nvs_last,tab:long_nvs_middle,tab:first_chunk_recall} are trained without them, so part of their gap to ScoutNVS could come from the training recipe rather than from where ScoutNVS looks.
\Cref{tab:supp_select_shared} removes this factor in the next-frame, held-out, and long-range recall settings: every row uses the same high-res model, that of \textsc{Config} E, with the same weights, training recipe, and budget of $K{=}256$ blocks (four frames), and only the selection changes.
Uniform keeps four evenly spaced frames, Recent keeps the four most recent frames as a sliding window does, and Frustum overlap keeps the four frames whose frustums overlap the target the most.
With Recent or Frustum overlap, the model thus acts as the sliding-window or pose-overlap variant of LVSM$^\dagger$, but trained as ScoutNVS.
Attention gives the best results in every metric with held-out frames and in long-range recall, at every $N$.
Recent does well only for the next frame, whose most recent frames usually see the target, and is on par with attention at 1024 frames; with held-out frames or in long-range recall, it keeps frames that miss the target and falls behind by more than 10\,dB.
Frustum overlap is the strongest alternative in these two settings, but attention leads it by 2.4 to 3.5\,dB with held-out frames and by up to 1.3\,dB in long-range recall, where its lead grows with $N$.
In these settings, where ScoutNVS looks, and not only how it is trained, thus explains its lead over the baselines.
We compare with depth-based selection in \cref{sec:supp_depth_selection} and test the same training choices on other architectures in \cref{sec:supp_recipe}.

\providecommand{\first}{}\providecommand{\second}{}
\renewcommand{\first}[1]{\textbf{#1}}
\renewcommand{\second}[1]{\underline{#1}}
\definecolor{groupbg}{HTML}{F5F5F5}
\begin{table}[t]
\centering
\caption{\textbf{Token selection under the same training recipe.}
All rows use the high-res model of \textsc{Config} E with the same weights, training recipe, and budget of $K{=}256$ blocks (four frames); only the selection differs.
Recent and Frustum overlap follow the sliding-window and pose-overlap variants of \cref{tab:long_nvs_last}, with four frames instead of eight.
Next frame, held-out frames, and long-range recall on ScanNet++ follow \cref{tab:long_nvs_last,tab:long_nvs_middle,tab:first_chunk_recall}, respectively.
All selectors use the same eight held-out targets per scene.}
\label{tab:supp_select_shared}
\setlength{\tabcolsep}{3pt}
\setlength{\aboverulesep}{0pt}
\setlength{\belowrulesep}{0pt}
\renewcommand{\arraystretch}{1.2}
\resizebox{\linewidth}{!}{%
\begin{tabular}{l ccc ccc ccc}
\toprule
Selection & PSNR$\uparrow$ & SSIM$\uparrow$ & LPIPS$\downarrow$ & PSNR$\uparrow$ & SSIM$\uparrow$ & LPIPS$\downarrow$ & PSNR$\uparrow$ & SSIM$\uparrow$ & LPIPS$\downarrow$ \\
\midrule
\rowcolor{groupbg}
\multicolumn{10}{@{}l}{\textit{Next frame}} \\
& \multicolumn{3}{c}{256 frames} & \multicolumn{3}{c}{512 frames} & \multicolumn{3}{c}{1024 frames} \\
\cmidrule(lr){2-4} \cmidrule(lr){5-7} \cmidrule(lr){8-10}
Random                    & 12.60 & 0.648 & 0.604 & 14.45 & 0.674 & 0.561 & 15.15 & 0.683 & 0.563 \\
Recent                    & \second{22.95} & \second{0.867} & \second{0.210} & \second{23.44} & \second{0.874} & \second{0.211} & \first{26.77} & \first{0.883} & \second{0.191} \\
Uniform                   & 18.24 & 0.781 & 0.311 & 18.25 & 0.766 & 0.337 & 21.19 & 0.786 & 0.301 \\
Frustum overlap           & 21.51 & 0.819 & 0.291 & 22.01 & 0.832 & 0.291 & 16.97 & 0.758 & 0.430 \\
\textbf{Attention (ours)} & \first{23.85} & \first{0.879} & \first{0.195} & \first{23.88} & \first{0.882} & \first{0.208} & \second{26.69} & \second{0.882} & \first{0.186} \\
\midrule
\rowcolor{groupbg}
\multicolumn{10}{@{}l}{\textit{Held-out frames}} \\
& \multicolumn{3}{c}{256 frames} & \multicolumn{3}{c}{512 frames} & \multicolumn{3}{c}{1024 frames} \\
\cmidrule(lr){2-4} \cmidrule(lr){5-7} \cmidrule(lr){8-10}
Random                    & 14.93 & 0.707 & 0.511 & 13.52 & 0.669 & 0.590 & 12.54 & 0.660 & 0.613 \\
Recent                    & 12.76 & 0.667 & 0.603 & 12.55 & 0.655 & 0.617 & 12.53 & 0.661 & 0.630 \\
Uniform                   & 15.04 & 0.711 & 0.512 & 14.23 & 0.684 & 0.542 & 14.26 & 0.690 & 0.539 \\
Frustum overlap           & \second{24.39} & \second{0.874} & \second{0.234} & \second{23.82} & \second{0.856} & \second{0.251} & \second{22.78} & \second{0.834} & \second{0.302} \\
\textbf{Attention (ours)} & \first{26.82} & \first{0.926} & \first{0.154} & \first{26.90} & \first{0.917} & \first{0.158} & \first{26.28} & \first{0.909} & \first{0.174} \\
\midrule
\rowcolor{groupbg}
\multicolumn{10}{@{}l}{\textit{Long-range recall}} \\
& \multicolumn{3}{c}{$N{=}16$} & \multicolumn{3}{c}{$N{=}64$} & \multicolumn{3}{c}{$N{=}256$} \\
\cmidrule(lr){2-4} \cmidrule(lr){5-7} \cmidrule(lr){8-10}
Random                    & 21.21 & 0.789 & 0.297 & 13.74 & 0.632 & 0.599 & 13.56 & 0.636 & 0.610 \\
Recent                    & 15.28 & 0.660 & 0.530 & 13.09 & 0.621 & 0.626 & 12.93 & 0.623 & 0.636 \\
Uniform                   & 25.63 & 0.884 & 0.169 & 24.43 & 0.891 & 0.169 & 23.63 & 0.904 & 0.160 \\
Frustum overlap           & \second{29.66} & \second{0.929} & \second{0.129} & \second{29.17} & \second{0.923} & \second{0.133} & \second{28.26} & \second{0.915} & \second{0.148} \\
\textbf{Attention (ours)} & \first{30.12} & \first{0.932} & \first{0.125} & \first{29.79} & \first{0.933} & \first{0.125} & \first{29.53} & \first{0.935} & \first{0.126} \\
\bottomrule
\end{tabular}%
}
\vspace{-3mm}
\end{table}

\subsection{Similar Attention Across Resolutions}
\label{sec:supp_attention_mass}

ScoutNVS decides where its high-res model looks from the attention of a $64^2$ model.
This choice is motivated by an observation: attention at $64^2$ concentrates on largely the same regions of the context as attention at $512^2$.
We split every observed frame into $8{\times}8$ blocks of $64{\times}64$ pixels and record the attention of the target to each block in the official LVSM at $512^2$, averaged over layers, heads, and target pixels.
We then rank the blocks by the attention of a $64^2$ model or by a heuristic, take the top $1/8$, and measure the share of LVSM's attention inside them, relative to the share inside the top $1/8$ under LVSM's own attention.
We use 100 scenes with four targets each, on RealEstate10K with 2 and 8 views and on DL3DV with 32 and 64 views.
In \cref{tab:supp_attention_mass}, the top blocks of the scout hold more than 87\% of this share, and those of an LVSM trained at $64^2$ more than 75\%.
The blocks chosen at random, by recency, or by frustum overlap hold far less once there are more than two views.
A model with $64{\times}$ fewer tokens per frame thus already attends largely where a full-resolution model does, which lets the scout decide where the high-res model looks.

\providecommand{\first}{}\providecommand{\second}{}
\renewcommand{\first}[1]{\textbf{#1}}
\renewcommand{\second}[1]{\underline{#1}}
\begin{table}[t]
\centering
\caption{\textbf{Similar attention across resolutions.}
Share of the attention of LVSM at $512^2$ inside the top $1/8$ of the blocks under each ranking, relative to that inside the top $1/8$ under its own attention.}
\label{tab:supp_attention_mass}
\setlength{\tabcolsep}{4pt}
\setlength{\aboverulesep}{0pt}
\setlength{\belowrulesep}{0pt}
\renewcommand{\arraystretch}{1.2}
\resizebox{\linewidth}{!}{%
\begin{tabular}{l cc cc}
\toprule
& \multicolumn{2}{c}{RealEstate10K} & \multicolumn{2}{c}{DL3DV} \\
\cmidrule(lr){2-3} \cmidrule(lr){4-5}
Ranking & 2 views & 8 views & 32 views & 64 views \\
\midrule
Random                & 0.601 & 0.261 & 0.183 & 0.204 \\
Recent                & 0.570 & 0.301 & 0.209 & 0.269 \\
Frustum overlap       & 0.777 & 0.361 & 0.718 & 0.643 \\
LVSM at $64^2$        & \second{0.903} & \second{0.755} & \second{0.879} & \second{0.849} \\
\textbf{Scout (ours)} & \first{0.917} & \first{0.931} & \first{0.916} & \first{0.873} \\
\bottomrule
\end{tabular}%
}
\vspace{-3mm}
\end{table}

\subsection{Token Selection with the Full Model}
\label{sec:supp_select_full}

\Cref{tab:supp_select_recall} repeats \cref{tab:abl_main_dl3dv128}a in the long-range recall setting of \cref{tab:first_chunk_recall}, with the full model, including block-sparse attention.
Recent loses the early frames that saw the target and falls far behind at every $N$, and Uniform and Random also drop as $N$ grows.
Frustum overlap finds these frames from the camera poses, but attention stays ahead, and its lead grows with $N$, to 1.5\,dB at $N{=}256$.

\providecommand{\first}{}\providecommand{\second}{}
\renewcommand{\first}[1]{\textbf{#1}}
\renewcommand{\second}[1]{\underline{#1}}
\begin{table}[t]
\centering
\caption{\textbf{Token selection in long-range recall with the full model.}
As in \cref{tab:abl_main_dl3dv128}a, all rows use the default model and a budget of $K{=}256$ blocks (four frames), and only the selection differs.
As in \cref{tab:first_chunk_recall}, after observing $N$ frames of a ScanNet++ sequence in order, its first frame, which is excluded from the context, is rendered.}
\label{tab:supp_select_recall}
\setlength{\tabcolsep}{3pt}
\setlength{\aboverulesep}{0pt}
\setlength{\belowrulesep}{0pt}
\renewcommand{\arraystretch}{1.2}
\resizebox{\linewidth}{!}{%
\begin{tabular}{l ccc ccc ccc}
\toprule
\multirow{2}{*}{Selection} & \multicolumn{3}{c}{$N{=}16$} & \multicolumn{3}{c}{$N{=}64$} & \multicolumn{3}{c}{$N{=}256$} \\
\cmidrule(lr){2-4} \cmidrule(lr){5-7} \cmidrule(lr){8-10}
& PSNR$\uparrow$ & SSIM$\uparrow$ & LPIPS$\downarrow$ & PSNR$\uparrow$ & SSIM$\uparrow$ & LPIPS$\downarrow$ & PSNR$\uparrow$ & SSIM$\uparrow$ & LPIPS$\downarrow$ \\
\midrule
Random                    & 23.18 & 0.811 & 0.279 & 15.97 & 0.634 & 0.613 & 15.27 & 0.632 & 0.631 \\
Recent                    & 18.15 & 0.678 & 0.522 & 14.92 & 0.622 & 0.642 & 13.91 & 0.615 & 0.665 \\
Uniform                   & 26.58 & 0.912 & 0.149 & 23.81 & 0.878 & 0.163 & 23.90 & 0.907 & 0.152 \\
Frustum overlap           & \second{30.46} & \second{0.933} & \second{0.127} & \second{30.05} & \second{0.925} & \second{0.130} & \second{28.71} & \second{0.909} & \second{0.156} \\
\textbf{Attention (ours)} & \first{30.92} & \first{0.935} & \first{0.124} & \first{30.76} & \first{0.936} & \first{0.123} & \first{30.18} & \first{0.935} & \first{0.126} \\
\bottomrule
\end{tabular}%
}
\vspace{-3mm}
\end{table}

\subsection{Latency Breakdown}
\label{sec:supp_time}

\Cref{tab:supp_time} splits the latency of \cref{tab:long_nvs_last} into the time to observe one frame and the time to render one target.
ScoutNVS observes a frame in at most 2\,ms, at least 10$\times$ faster than any baseline, since the scout encodes it at $64{\times}64$ pixels.
Methods with a fixed-size memory (LaCT$^\dagger$, FSM, and Token memory) render faster, but they spend about 30\,ms per frame updating their memory at full resolution.
Rendering with ScoutNVS takes less than 6\,ms longer at 1024 frames than at 128, since only the scout's pass over the cache grows with $N$, while its high-res model always reads $K$ blocks.
Its total time per frame is thus the lowest at every $N$.
Efficient-LVSM$^\dagger$ and tttLRM instead render more slowly as the context grows, and run out of memory beyond 256 frames, as LVSM$^\dagger$ does beyond 128.

\providecommand{\first}{}\providecommand{\second}{}
\renewcommand{\first}[1]{\textbf{#1}}
\renewcommand{\second}[1]{\underline{#1}}
\providecommand{\oom}{\textcolor{gray}{OOM}}

\begin{table}[t]
\centering
\caption{\textbf{Latency breakdown.}
Time (ms) on ScanNet++ when frame $N$ is rendered from the first $N{-}1$ frames.
Observe: time to observe a chunk of four input frames, divided by four.
Render: time to render one target.
Total: their sum (up to rounding), the latency in \cref{tab:long_nvs_last}.
ScoutNVS observes a frame at least 10$\times$ faster than any baseline, since its low-res scout encodes it at $64{\times}64$ pixels.}
\label{tab:supp_time}
\setlength{\tabcolsep}{2pt}
\setlength{\aboverulesep}{0pt}
\setlength{\belowrulesep}{0pt}
\renewcommand{\arraystretch}{1.2}
\resizebox{\linewidth}{!}{%
\begin{tabular}{l ccc ccc ccc ccc}
\toprule
\multirow{2}{*}{Method}
& \multicolumn{3}{c}{$N{=}128$}
& \multicolumn{3}{c}{$N{=}256$}
& \multicolumn{3}{c}{$N{=}512$}
& \multicolumn{3}{c}{$N{=}1024$} \\
\cmidrule(lr){2-4} \cmidrule(lr){5-7} \cmidrule(lr){8-10} \cmidrule(lr){11-13}
& Observe & Render & Total
& Observe & Render & Total
& Observe & Render & Total
& Observe & Render & Total \\
\midrule
LVSM$^\dagger$
  & 391.3 & 388.7 & 780.0
  & \oom{} & \oom{} & \oom{}
  & \oom{} & \oom{} & \oom{}
  & \oom{} & \oom{} & \oom{} \\
Efficient-LVSM$^\dagger$
  & \second{15.5} & 166.3 & 181.8
  & \second{15.4} & 315.2 & 330.6
  & \oom{} & \oom{} & \oom{}
  & \oom{} & \oom{} & \oom{} \\
LaCT$^\dagger$
  & 28.5 & \second{13.4} & 41.9
  & 28.9 & 15.5 & 44.3
  & \second{28.9} & 15.0 & 43.9
  & \second{28.9} & 15.3 & 44.1 \\
FSM
  & 32.0 & 14.7 & 46.6
  & 32.3 & \second{15.4} & 47.7
  & 32.0 & \second{14.1} & 46.1
  & 30.4 & \second{14.9} & 45.3 \\
Token memory
  & 30.5 & \first{10.4} & \second{40.9}
  & 30.2 & \first{9.1} & \second{39.3}
  & 30.4 & \first{10.6} & \second{41.0}
  & 30.7 & \first{11.3} & \second{42.0} \\
tttLRM
  & 68.4 & 39.8 & 108.2
  & 66.7 & 109.9 & 176.6
  & \oom{} & \oom{} & \oom{}
  & \oom{} & \oom{} & \oom{} \\
\textbf{ScoutNVS (Ours)}
  & \first{1.4} & 32.5 & \first{33.9}
  & \first{1.5} & 33.5 & \first{35.0}
  & \first{1.7} & 34.6 & \first{36.3}
  & \first{2.0} & 38.2 & \first{40.2} \\
\bottomrule
\end{tabular}%
}
\vspace{-3mm}
\end{table}

\subsection{Scaling to 4{,}096 Frames}
\label{sec:supp_long}

\begin{figure}[t]
  \centering
  \includegraphics[width=\linewidth]{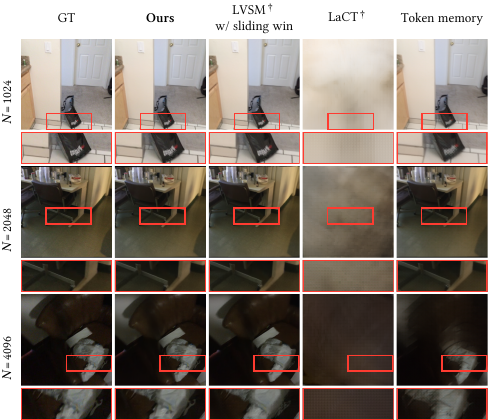}
  \caption{\textbf{Scaling to 4{,}096 frames on ScanNet.}
  Next-frame renderings after observing $N$ frames (rows) by LVSM$^\dagger$ w/ sliding window, LaCT$^\dagger$, and ScoutNVS, with the ground truth (columns).}
  \label{fig:supp_qual_scannet}
\end{figure}

ScanNet~\cite{dai2017scannet} contains long indoor scans captured at 30\,fps, which lets us extend the stream up to $N{=}4096$ observed frames, about 2.3 minutes of capture.
\Cref{tab:supp_scannet_long} reports the next-frame protocol as $N$ grows, together with the memory and latency of ScoutNVS, and \cref{fig:supp_qual_scannet} shows renderings.
ScoutNVS has the highest PSNR and the lowest LPIPS at every $N$, up to 4096 frames.
The sliding-window variant of LVSM$^\dagger$ comes closest, within 1.2\,dB, since at 30\,fps the most recent frames see most of the next frame, whereas the methods with a fixed-size memory are more than 6\,dB behind.
LVSM$^\dagger$, Efficient-LVSM$^\dagger$, and tttLRM run out of memory at all of these lengths.
Since ScoutNVS keeps every observed frame in its cache, its memory grows with $N$, to 33.3\,GB at 4096 frames, while its latency rises only from 41 to 49\,ms.

\subsection{Camera Poses}
\label{sec:supp_pose}

All methods in the paper take ground-truth camera poses.
We test how they behave when the poses are estimated online.

\paragraph{NVS with online estimated poses.}
We replace the ground-truth poses with poses that TTT3R~\cite{chen2026ttt3r} estimates online from the same stream.
We keep the ground-truth intrinsics, since a deployed camera is calibrated once, whereas its pose changes at every frame.
Like the NVS methods, TTT3R observes each frame once, in order, and never revises a pose once it outputs it, so each frame is encoded with its final pose.
These poses are defined only up to a similarity transform, so we align them to the ground truth with one similarity transform fitted on the observed frames.
\Cref{tab:supp_pose_est} reports the results.
ScoutNVS is on par with the sliding-window variant of LVSM$^\dagger$ on RealEstate10K and the best in PSNR and SSIM on DL3DV and ScanNet++.
On ScanNet++, with the longest streams, it leads by 1.3\,dB in PSNR, so its advantage on long streams holds with estimated poses.

\providecommand{\first}{}\providecommand{\second}{}
\renewcommand{\first}[1]{\textbf{#1}}
\renewcommand{\second}[1]{\underline{#1}}
\providecommand{\oom}{\textcolor{gray}{OOM}}
\definecolor{groupbg}{HTML}{F5F5F5}

\begin{table}[t]
\centering
\caption{\textbf{Scaling to 4{,}096 frames on ScanNet.}
Frame $N$ is rendered from the first $N{-}1$ frames, observed in order, at 30\,fps.
Because no method is trained on ScanNet, we include training scans alongside validation scans for $N{=}2048$ and $4096$, as few validation scans are that long.
Bottom rows: peak memory and latency of ScoutNVS.}
\label{tab:supp_scannet_long}
\setlength{\tabcolsep}{3pt}
\setlength{\aboverulesep}{0pt}
\setlength{\belowrulesep}{0pt}
\renewcommand{\arraystretch}{1.2}
\resizebox{\linewidth}{!}{%
\begin{tabular}{l ccc ccc ccc}
\toprule
\multirow{2}{*}{Method}
& \multicolumn{3}{c}{$N{=}1024$}
& \multicolumn{3}{c}{$N{=}2048$}
& \multicolumn{3}{c}{$N{=}4096$} \\
\cmidrule(lr){2-4} \cmidrule(lr){5-7} \cmidrule(lr){8-10}
& PSNR$\uparrow$ & SSIM$\uparrow$ & LPIPS$\downarrow$
& PSNR$\uparrow$ & SSIM$\uparrow$ & LPIPS$\downarrow$
& PSNR$\uparrow$ & SSIM$\uparrow$ & LPIPS$\downarrow$ \\
\midrule
LVSM$^\dagger$           & \oom{} & \oom{} & \oom{} & \oom{} & \oom{} & \oom{} & \oom{} & \oom{} & \oom{} \\
\quad w/ sliding window  & \second{31.58} & \second{0.910} & \second{0.177} & \second{31.43} & \second{0.912} & \second{0.185} & \second{30.53} & \first{0.884} & \second{0.216} \\
\quad w/ pose overlap    & 30.96 & 0.904 & 0.189 & 30.53 & 0.901 & 0.207 & 29.59 & 0.869 & 0.237 \\
Efficient-LVSM$^\dagger$ & \oom{} & \oom{} & \oom{} & \oom{} & \oom{} & \oom{} & \oom{} & \oom{} & \oom{} \\
\quad w/ sliding window  & 24.71 & 0.802 & 0.288 & 24.59 & 0.807 & 0.295 & 24.07 & 0.771 & 0.332 \\
\quad w/ pose overlap    & 24.83 & 0.805 & 0.286 & 24.39 & 0.806 & 0.305 & 23.65 & 0.764 & 0.338 \\
LaCT$^\dagger$           & 14.07 & 0.599 & 0.630 & 12.72 & 0.566 & 0.677 & 11.73 & 0.515 & 0.717 \\
FSM                      & 13.06 & 0.299 & 0.740 & 12.48 & 0.286 & 0.746 & 12.30 & 0.264 & 0.756 \\
Token memory             & 26.35 & 0.816 & 0.203 & 25.58 & 0.807 & 0.219 & 24.64 & 0.766 & 0.250 \\
tttLRM                   & \oom{} & \oom{} & \oom{} & \oom{} & \oom{} & \oom{} & \oom{} & \oom{} & \oom{} \\
\textbf{ScoutNVS (Ours)} & \first{32.74} & \first{0.914} & \first{0.170} & \first{32.61} & \first{0.915} & \first{0.176} & \first{31.19} & \first{0.884} & \first{0.212} \\
\midrule
\rowcolor{groupbg}
\multicolumn{10}{@{}l}{\textit{Cost of ScoutNVS}} \\
Memory (GB)
  & \multicolumn{3}{c}{9.1}
  & \multicolumn{3}{c}{17.1}
  & \multicolumn{3}{c}{33.3} \\
Latency (ms)
  & \multicolumn{3}{c}{40.9}
  & \multicolumn{3}{c}{41.4}
  & \multicolumn{3}{c}{49.3} \\
\bottomrule
\end{tabular}%
}
\vspace{-3mm}
\end{table}

\providecommand{\first}{}\providecommand{\second}{}
\renewcommand{\first}[1]{\textbf{#1}}
\renewcommand{\second}[1]{\underline{#1}}
\providecommand{\oom}{\textcolor{gray}{OOM}}

\begin{table}[t]
\centering
\caption{\textbf{NVS with online estimated poses.}
Frame $N$ is rendered from the first $N{-}1$ frames, observed in order, with poses estimated online by TTT3R~\cite{chen2026ttt3r} from the same stream and ground-truth intrinsics.
The poses are aligned to the ground truth with a similarity transform; their ATE, relative to the extent of the ground-truth trajectory, is 4.4\% on RealEstate10K, 6.1\% on DL3DV, and 14.1\% on ScanNet++.
For comparison, \cref{tab:long_nvs_last} gives the results with ground-truth poses.}
\label{tab:supp_pose_est}
\setlength{\tabcolsep}{2.5pt}
\setlength{\aboverulesep}{0pt}
\setlength{\belowrulesep}{0pt}
\renewcommand{\arraystretch}{1.2}
\resizebox{\linewidth}{!}{%
\begin{tabular}{l ccc ccc ccc}
\toprule
\multirow{3}{*}{Method}
& \multicolumn{3}{c}{\textbf{RealEstate10K}}
& \multicolumn{3}{c}{\textbf{DL3DV}}
& \multicolumn{3}{c}{\textbf{ScanNet++}} \\
\cmidrule(lr){2-4} \cmidrule(lr){5-7} \cmidrule(lr){8-10}
& \multicolumn{3}{c}{128 frames} & \multicolumn{3}{c}{128 frames} & \multicolumn{3}{c}{256 frames} \\
\cmidrule(lr){2-4} \cmidrule(lr){5-7} \cmidrule(lr){8-10}
& PSNR$\uparrow$ & SSIM$\uparrow$ & LPIPS$\downarrow$
& PSNR$\uparrow$ & SSIM$\uparrow$ & LPIPS$\downarrow$
& PSNR$\uparrow$ & SSIM$\uparrow$ & LPIPS$\downarrow$ \\
\midrule
LVSM$^\dagger$
  & 25.82 & 0.810 & 0.203
  & 19.69 & 0.568 & 0.343
  & \oom{} & \oom{} & \oom{} \\
\quad w/ sliding window
  & \first{29.14} & \first{0.887} & 0.103
  & \second{19.85} & \second{0.581} & 0.314
  & \second{17.15} & \second{0.692} & 0.410 \\
\quad w/ pose overlap
  & 28.06 & 0.863 & 0.131
  & 19.40 & 0.570 & 0.332
  & 15.74 & 0.668 & 0.460 \\
Efficient-LVSM$^\dagger$
  & 27.42 & 0.851 & 0.118
  & 19.01 & 0.541 & 0.329
  & 16.01 & 0.662 & 0.416 \\
\quad w/ sliding window
  & 28.37 & 0.869 & 0.109
  & 19.15 & 0.548 & 0.321
  & 15.76 & 0.663 & 0.409 \\
\quad w/ pose overlap
  & 27.41 & 0.849 & 0.137
  & 18.90 & 0.546 & 0.338
  & 14.93 & 0.648 & 0.459 \\
LaCT$^\dagger$
  & 22.62 & 0.736 & 0.215
  & 17.51 & 0.465 & 0.402
  & 14.09 & 0.646 & 0.545 \\
FSM
  & 18.41 & 0.556 & 0.589
  & 17.09 & 0.423 & 0.538
  & 13.89 & 0.416 & 0.724 \\
Token memory
  & 27.45 & 0.847 & \second{0.102}
  & 18.44 & 0.496 & \first{0.296}
  & 16.51 & 0.649 & \first{0.364} \\
tttLRM
  & 19.63 & 0.688 & 0.336
  & 16.70 & 0.461 & 0.486
  & 14.14 & 0.620 & 0.597 \\
\textbf{ScoutNVS (Ours)}
  & \second{29.06} & \second{0.886} & \first{0.102}
  & \first{20.04} & \first{0.588} & \second{0.305}
  & \first{18.48} & \first{0.704} & \second{0.402} \\
\bottomrule
\end{tabular}%
}
\vspace{-3mm}
\end{table}

\paragraph{Online camera normalization for unknown scene scale.}
PRoPE is invariant to rigid changes of the world frame but sensitive to translation scale.
Our benchmark uses the full sequence to set the scale (\cref{sec:supp_cam_norm}).
A fixed scale estimated from the first four poses gives only 10.73\,dB at 512 frames on ScanNet++ (\cref{tab:causal_scale}a).
We start with the same four poses online. When the camera moves beyond twice the current scale, we recompute it from the poses seen so far and re-encode cached frames with the scout.
This restores PSNR to 23.66\,dB, within 0.05\,dB of sequence-wide scaling.
At 256 frames, we average 4.3 resets per stream and latency rises from 35.0 to 35.5\,ms.
Across the settings in \cref{tab:causal_scale}b, PSNR drops by at most 0.25\,dB.
On the six ScanNet++ scenes with 1{,}024 frames, the changes are $+0.47$\,dB for next frames and $-1.12$\,dB for held-out frames.

\subsection{Temporal Consistency}
\label{sec:supp_temporal}

Before observing each chunk of four frames, we render its four frames from the frames observed so far, so that the renderings form a video along the input trajectory.
We measure flicker with tLP~\cite{chu2020learning}, which compares the LPIPS between consecutive rendered frames with that between the corresponding ground-truth frames (\cref{sec:supp_metrics}).
\Cref{tab:supp_temporal} reports the results.
ScoutNVS has the highest PSNR and the lowest LPIPS and tLP.
The sliding-window variant of LVSM$^\dagger$ comes closest in PSNR and LPIPS, but is 2.5\,dB lower and flickers more.
Efficient-LVSM$^\dagger$ and tttLRM flicker almost as little but are more than 3.7\,dB lower in PSNR, and the methods with a fixed-size memory flicker more than twice as much as ScoutNVS.

\providecolor{groupbg}{HTML}{F5F5F5}
\begin{table}[t]
\centering
\caption{\textbf{Online camera normalization.}
(a) We use PRoPE throughout. The last two rows give mean reset counts and latency with online resets.
(b) $\Delta$ is PSNR with online resets minus PSNR with sequence-wide scaling (dB). Held-out results use eight targets per scene. RE10K denotes RealEstate10K.}
\label{tab:causal_scale}
\setlength{\tabcolsep}{1.9pt}
\setlength{\aboverulesep}{0pt}
\setlength{\belowrulesep}{0pt}
\renewcommand{\arraystretch}{1.18}
\resizebox{\linewidth}{!}{%
\begin{tabular}{@{}l ccc ccc ccc@{}}
\toprule
\rowcolor{groupbg}[0pt][0pt]
\multicolumn{10}{@{}l}{\large\textit{(a) Next frame on ScanNet++}}\\
\multirow{2}{*}{Camera scale}
& \multicolumn{3}{c}{128 frames}
& \multicolumn{3}{c}{256 frames}
& \multicolumn{3}{c}{512 frames} \\
\cmidrule(lr){2-4} \cmidrule(lr){5-7} \cmidrule(lr){8-10}
& PSNR$\uparrow$ & SSIM$\uparrow$ & LPIPS$\downarrow$
& PSNR$\uparrow$ & SSIM$\uparrow$ & LPIPS$\downarrow$
& PSNR$\uparrow$ & SSIM$\uparrow$ & LPIPS$\downarrow$ \\
\midrule
Sequence-wide  & 23.33 & 0.885 & 0.211 & 23.72 & 0.878 & 0.200 & 23.71 & 0.873 & 0.219 \\
Fixed initial scale & 11.21 & 0.073 & 0.833 & 11.14 & 0.067 & 0.832 & 10.73 & 0.045 & 0.864 \\
Online + reset & 23.27 & 0.883 & 0.214 & 23.83 & 0.878 & 0.201 & 23.66 & 0.869 & 0.222 \\
\midrule
Resets per stream & \multicolumn{3}{c}{3.8} & \multicolumn{3}{c}{4.3} & \multicolumn{3}{c}{4.9} \\
Latency (ms) & \multicolumn{3}{c}{34.5} & \multicolumn{3}{c}{35.5} & \multicolumn{3}{c}{36.8} \\
\midrule
\end{tabular}%
}\par\nointerlineskip
\scriptsize
\renewcommand{\arraystretch}{1.28}
\begin{tabular*}{\linewidth}{@{\extracolsep{\fill}}llrrrr@{}}
\rowcolor{groupbg}[0pt][0pt]
\multicolumn{6}{@{}l}{\textit{(b) PSNR across datasets and tasks}}\\
Task & Dataset & $N$ & Seq.-wide & Online + reset & $\Delta$\\
\midrule
\multirow{4}{*}{Next frame}
 & RE10K     & 128   & 35.21 & 35.03 & $-0.18$\\
 & DL3DV     & 128   & 26.90 & 26.82 & $-0.08$\\
 & ScanNet++ & 512   & 23.71 & 23.66 & $-0.05$\\
 & ScanNet   & 1024  & 32.74 & 32.63 & $-0.11$\\
\midrule
\multirow{3}{*}{Held-out frames}
 & RE10K     & 128   & 37.27 & 37.02 & $-0.25$\\
 & DL3DV     & 128   & 25.91 & 25.83 & $-0.08$\\
 & ScanNet++ & 512   & 25.90 & 25.67 & $-0.23$\\
\midrule
Long-range recall & ScanNet++ & 256 & 30.18 & 29.93 & $-0.25$\\
\bottomrule
\end{tabular*}
\vspace{-3mm}
\end{table}

\subsection{Training a 3D Gaussian Head}
\label{sec:supp_gs_head}

ScoutNVS renders each view with its own pass of the high-res model, so several views of the same moment, as a stereo display needs, are costly and need not agree with each other.
3D Gaussians avoid both, since they are predicted once and splatted into nearby views, so we train a decoder head that predicts them instead of pixel patches.
We freeze ScoutNVS with $K{=}256$ and add the head to its high-res model.
The head reads the high-res target tokens at layers 6, 12, 18, and 24 (the last), applies layer normalization, concatenates them into 3072 channels, and decodes the Gaussians with a single linear layer.
Each pixel receives two Gaussians along its target camera ray.
Each Gaussian is parameterized by depth, scale, rotation, opacity, and color.
The weights of the head are initialized to zero, except for the color weights of the last-layer features, which are initialized to those of the RGB output layer.
We call this model ScoutGS.

\providecommand{\first}{}\providecommand{\second}{}
\renewcommand{\first}[1]{\textbf{#1}}
\renewcommand{\second}[1]{\underline{#1}}

\begin{table}[t]
\centering
\caption{\textbf{Temporal consistency.}
Each chunk of four frames of 256-frame ScanNet++ streams is rendered before it is observed.
PSNR and LPIPS are averaged over the rendered frames, and tLP~\cite{chu2020learning} measures flicker between consecutive frames (\cref{sec:supp_metrics}).}
\label{tab:supp_temporal}
\setlength{\tabcolsep}{6pt}
\setlength{\aboverulesep}{0pt}
\setlength{\belowrulesep}{0pt}
\renewcommand{\arraystretch}{1.2}
\resizebox{0.8\linewidth}{!}{%
\begin{tabular}{l ccc}
\toprule
Method & PSNR$\uparrow$ & LPIPS$\downarrow$ & tLP$\downarrow$ \\
\midrule
LVSM$^\dagger$           & \oom{} & \oom{} & \oom{} \\
\quad w/ sliding window  & \second{18.99} & \second{0.317} & 0.057 \\
\quad w/ pose overlap    & 18.59 & 0.357 & 0.072 \\
Efficient-LVSM$^\dagger$ & 17.71 & 0.359 & 0.042 \\
\quad w/ sliding window  & 16.39 & 0.396 & 0.060 \\
\quad w/ pose overlap    & 16.24 & 0.428 & 0.094 \\
LaCT$^\dagger$           & 16.83 & 0.411 & 0.093 \\
FSM                      & 16.27 & 0.506 & 0.096 \\
Token memory             & 15.87 & 0.399 & 0.141 \\
tttLRM                   & 17.09 & 0.389 & \second{0.041} \\
\textbf{ScoutNVS (Ours)} & \first{21.50} & \first{0.280} & \first{0.037} \\
\bottomrule

\bottomrule
\end{tabular}%
}
\vspace{-3mm}
\end{table}

\providecolor{groupbg}{HTML}{F5F5F5}

\begin{table}[t]
\centering
\caption{\textbf{3D Gaussian head.}
Next-frame setting of \cref{tab:long_nvs_last} on DL3DV ($N{=}128$).
ScoutNVS decodes target pixels directly, whereas ScoutGS predicts 3D Gaussians once for the target view and rasterizes them into both the target and nearby views (\cref{sec:supp_gs_head}).
Cross views splat the target's Gaussians into frames $t{-}1$, $t{-}2$, and $t{-}4$ without re-running the network, reporting PSNR over covered pixels ($\hat{\alpha} > 0.5$) and mean coverage.
Latency uses the same approach as \cref{tab:long_nvs_last} for the target view and measures Gaussian rasterization alone for each additional cross view. We only report PSNR as it is a pixel-wise metric. Spatial metrics like SSIM / LPIPS on masked regions could be misleading.}
\label{tab:supp_gs_head}
\setlength{\tabcolsep}{4pt}
\setlength{\aboverulesep}{0pt}
\setlength{\belowrulesep}{0pt}
\renewcommand{\arraystretch}{1.2}
\resizebox{\linewidth}{!}{%
\begin{tabular}{l ccc c}
\toprule
Renderer & PSNR$\uparrow$ & SSIM$\uparrow$ & LPIPS$\downarrow$ & Latency (ms)$\downarrow$ \\
\midrule
\rowcolor{groupbg}
\multicolumn{5}{@{}l}{\textit{Target view ($N{=}128$)}} \\
Direct (ScoutNVS) & 26.90 & 0.846 & 0.159 & 33.9 \\
ScoutGS           & 25.77 & 0.818 & 0.217 & 34.4 \\
\midrule
\rowcolor{groupbg}
\multicolumn{5}{@{}l}{\textit{Cross views splatted from target Gaussians (covered pixels)}} \\
ScoutGS ($t{-}1$, 99\% cov.) & 23.71 & -- & -- & 0.8 \\
ScoutGS ($t{-}2$, 96\% cov.) & 20.54 & -- & -- & 0.8 \\
ScoutGS ($t{-}4$, 91\% cov.) & 17.22 & -- & -- & 0.8 \\
\bottomrule
\end{tabular}%
}

\vspace{12pt}
\includegraphics[width=\linewidth]{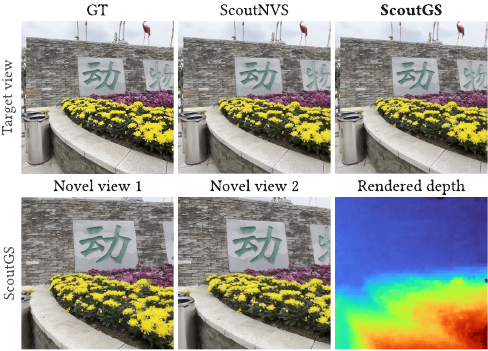}
\captionof{figure}{\textbf{3D Gaussian head.}
 ScoutNVS and ScoutGS renders with the ground truth (top), and novel side views with rendered inverse depth splatted from the same predicted Gaussians (bottom).}
\label{fig:supp_qual_gs}
\vspace{-3mm}
\end{table}

\paragraph{Training.}
\begingroup\displaywidowpenalty=10000
Reconstructing the scene in 3D needs auxiliary losses that keep its structure consistent across views.
We start with a simple target-aligned reconstruction loss.
If $\mathcal{G} = \{(\boldsymbol{\mu}_i, \boldsymbol{\Sigma}_i, \alpha_i, \mathbf{c}_i)\}$ are the Gaussian splats predicted for the target view $(I_t, P_t)$, and $(\hat{I}_P, \hat{\alpha}_P)$ are the RGB and accumulated alpha rasterized from $\mathcal{G}$ into camera $P$, the full loss is the original reconstruction loss of \cref{eq:loss} on the target view ($\lambda{=}0.25$) plus four auxiliary terms:
\begin{equation}
\begin{split}
  \mathcal{L}_{\text{GS}} =
  &\mathcal{L}_{\text{rec}}(\hat{I}_{P_t}, I_t) + \lambda_{\text{xv}}\,\mathcal{L}_{\text{xv}} +  \\
  &\lambda_{\text{gap}}\,\mathcal{L}_{\text{gap}} + \lambda_{\text{bin}}\,\mathcal{L}_{\text{bin}} + \lambda_{\text{sm}}\,\mathcal{L}_{\text{sm}},
\end{split}
\end{equation}
where $\lambda_{\text{xv}}{=}2.0$ and $\lambda_{\text{gap}}{=}\lambda_{\text{bin}}{=}\lambda_{\text{sm}}{=}0.1$.

\endgroup
During training, we also render $\mathcal{G}$ into a set $\mathcal{V}$ of context views, chosen by the distance of their camera centers to that of $P_t$ (distance ranks $\{0,1,2,4,6,12\}$).
For each view $v \in \mathcal{V}$, a coverage mask $M_v = \tilde{\alpha}_v > 0.5$ is obtained by rasterizing $\mathcal{G}$ (through a stop-gradient) with scaled covariances $s^2\boldsymbol{\Sigma}_i$ ($s{=}3$) and an opacity of 1.0.
We then define the cross-view reconstruction and ``coverage-gap'' losses over these pixels as:
\begin{equation}
\begin{split}
  &\mathcal{L}_{\text{xv}} = \big\lVert M_v \odot (\hat{I}_{P_v} - I_v) \big\rVert_2^2,
  \qquad \\
  &\mathcal{L}_{\text{gap}} = \big\lVert M_v \odot (1 - \hat{\alpha}_{P_v}) \big\rVert_1,
\end{split}
\end{equation}
averaged over masked pixels across $v \in \mathcal{V}$.

We also add an opacity regularization term to discourage floaters, and a smoothness term to regularize the front depth map $d$ ($\beta{=}10$):
\begin{equation}
\begin{split}
  &\mathcal{L}_{\text{bin}} = \frac{1}{|\mathcal{G}|}\sum_{i \in \mathcal{G}} \alpha_i (1 - \alpha_i),\\
  &\mathcal{L}_{\text{sm}} = \sum_{u \in \{x,y\}} \bigl|\Delta_u \log d\bigr|\, e^{-\beta\,\|\Delta_u I_t\|_1 / 3},
\end{split}
\end{equation}
where $\Delta_x$ and $\Delta_y$ are finite differences along the image axes on the front-most Gaussian layer, averaged over pixels.

ScoutGS is fine-tuned for 30k steps with a learning rate of $10^{-3}$, one target at a time, as in Stage~2.
\Cref{tab:supp_gs_head} evaluates both renderers on DL3DV ($N{=}128$, next-frame protocol), and \cref{fig:supp_qual_gs} shows qualitative results.
At the target view, ScoutGS achieves 25.77\,dB PSNR (vs.\ 26.90\,dB for direct pixel decoding) while keeping the entire ScoutNVS backbone frozen and adding only 0.5\,ms of head and rasterization overhead (34.4 vs.\ 33.9\,ms).
Once predicted, the same Gaussians can be splatted into nearby views in 0.8\,ms per view with 23.71, 20.54, and 17.22\,dB PSNR across frames $t{-}1$, $t{-}2$, and $t{-}4$ (99\%, 96\%, and 91\% coverage).
Replacing the predicted depths with a flat plane at the scene's median depth reduces cross-view PSNR to 13.67, 13.42, and 12.75\,dB (ScoutGS outperforms the flat control on all 16 evaluated scenes at every offset), confirming that the linear head recovers coherent 3D geometry rather than a flat billboard.

\subsection{Sparse Views}
\label{sec:supp_sparse}

\begin{figure}[t]
  \centering
  \includegraphics[width=\linewidth]{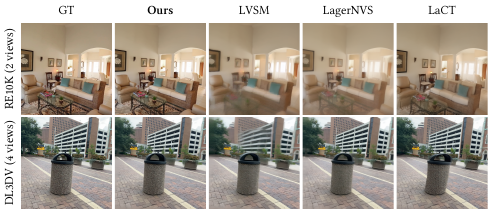}
  \caption{\textbf{Sparse views.}
  Renderings by the offline methods and ScoutNVS in the setting of \cref{tab:sparse_view}, with the ground truth.}
  \label{fig:supp_qual_sparse}
\end{figure}

\Cref{fig:supp_qual_sparse} shows renderings in the sparse-view setting of \cref{tab:sparse_view}.

\subsection{High-Resolution Rendering}
\label{sec:exp_highres}

We use DL3DV with $N{=}128$ frames in the next-frame setting of \cref{tab:long_nvs_last}.
ScoutNVS, LaCT$^\dagger$, FSM, and Token memory are fine-tuned at $1024{\times}576$ from their $512^2$ checkpoints: ScoutNVS for its Stage~2, and the others for 20k steps.
LVSM$^\dagger$ and Efficient-LVSM$^\dagger$ run out of memory at this resolution, and tttLRM uses its official checkpoint, trained at $536{\times}960$.
\Cref{tab:highres_scaling} reports the results, and \cref{fig:supp_qual_highres} shows renderings.
ScoutNVS leads every method by more than 5\,dB in PSNR, with the lowest memory and latency, since its high-res model still reads $K{=}256$ blocks, so the number of observed tokens it attends to does not grow with the resolution.

\providecommand{\first}{}\providecommand{\second}{}
\renewcommand{\first}[1]{\textbf{#1}}
\renewcommand{\second}[1]{\underline{#1}}
\providecommand{\oom}{\textcolor{gray}{OOM}}

\begin{table}[t]
  \centering
  \caption{\textbf{High-resolution rendering.}
  Frame $N{=}128$ of each DL3DV sequence is rendered at $1024{\times}576$ from the first $N{-}1$ frames, observed in order, as in \cref{tab:long_nvs_last}.
  LaCT$^\dagger$, FSM, Token memory, and ScoutNVS are fine-tuned at this resolution, and tttLRM uses its official checkpoint, trained at $536{\times}960$.
  Memory: peak GPU memory.
  Latency: time to observe one frame and render one target.}
  \label{tab:highres_scaling}
  \footnotesize
  \setlength{\tabcolsep}{3pt}
  \begin{tabular*}{\columnwidth}{@{\extracolsep{\fill}}lccccc}
    \toprule
    \multirow{2}{*}{Method} & \multirow{2}{*}{PSNR$\uparrow$} & \multirow{2}{*}{SSIM$\uparrow$} & \multirow{2}{*}{LPIPS$\downarrow$} & Memory & Latency \\
    & & & & GB$\downarrow$ & ms$\downarrow$ \\
    \midrule
    LVSM$^\dagger$           & \oom{} & \oom{} & \oom{} & \oom{} & \oom{} \\
    Efficient-LVSM$^\dagger$ & \oom{} & \oom{} & \oom{} & \oom{} & \oom{} \\
    LaCT$^\dagger$           & 15.93 & 0.465 & 0.516 & \second{6.4} & \second{113.3} \\
    FSM                      & 15.85 & 0.384 & 0.666 & 8.1 & 123.3 \\
    Token memory             & 18.52 & 0.514 & \second{0.324} & 7.7 & 115.9 \\
    tttLRM                   & \second{20.23} & \second{0.708} & 0.325 & 25.9 & 141.3 \\
    \textbf{ScoutNVS (Ours)} & \first{25.76} & \first{0.811} & \first{0.206} & \first{5.7} & \first{62.2} \\
    \bottomrule
  \end{tabular*}

  \vspace{12pt}
  \includegraphics[width=\linewidth]{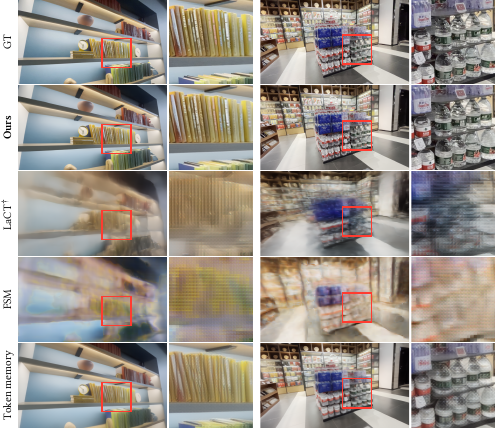}
  \captionof{figure}{\textbf{High-resolution rendering.}
  Renderings at $1024{\times}576$ on DL3DV by the online methods and ScoutNVS (rows), with the ground truth.}
  \label{fig:supp_qual_highres}
  \vspace{-3mm}
\end{table}

\subsection{Adding Earlier Frames at Fixed Spacing}
\label{sec:supp_history}

In \cref{tab:frame_spacing_scannetpp}, reducing the stride samples the same trajectory more densely.
Here we extend the trajectory backwards while keeping the last 128 observations fixed.
We render frame 512 of each of 35 ScanNet++ scenes from frames 384--511, 256--511, or 1--511.
The sliding window sees the same eight frames in all three cases.

\begin{table}[t]
\centering
\caption{\textbf{Adding earlier frames on ScanNet++.}
PSNR (dB) for frame 512 from the last 128 frames and the change when we prepend 128 or 383 more frames in the same 35 scenes.}
\label{tab:supp_history}
\small
\setlength{\tabcolsep}{2pt}
\setlength{\aboverulesep}{0pt}
\setlength{\belowrulesep}{0pt}
\renewcommand{\arraystretch}{1.2}
\begin{tabular*}{\linewidth}{@{\extracolsep{\fill}}lccc@{}}
\toprule
& PSNR$\uparrow$ & \multicolumn{2}{c}{$\Delta$PSNR vs.\ 128 frames}\\
\cmidrule(lr){2-2}\cmidrule(lr){3-4}
Method & 128 frames & 256 frames & 511 frames\\
\midrule
LVSM$^\dagger$ w/ sliding window & \second{20.84} & $0.00$ & $0.00$\\
LaCT$^\dagger$ & 17.21 & $-2.28$ & $-3.90$\\
FSM & 16.74 & $-2.43$ & $-4.09$\\
Token memory & 17.28 & $0.00$ & $+0.14$\\
\textbf{ScoutNVS (Ours)} & \first{23.94} & $-0.21$ & $-0.21$\\
\bottomrule
\end{tabular*}
\vspace{-3mm}
\end{table}

Adding 383 earlier frames lowers PSNR by 0.21\,dB for ScoutNVS, compared with 3.90\,dB for LaCT$^\dagger$ and 4.09\,dB for FSM (\cref{tab:supp_history}).
Token memory also changes little, but starts 6.66\,dB below ScoutNVS.
With the full history, ScoutNVS still leads the sliding window by 2.89\,dB.

\subsection{Failure Cases}
\label{sec:supp_failure}

\edef\restoreSuppTopCount{\noexpand\setcounter{topnumber}{\arabic{topnumber}}}
\setcounter{topnumber}{1}
\suppressfloats[t]
\begin{figure}[t]
  \centering
  \includegraphics[width=\linewidth]{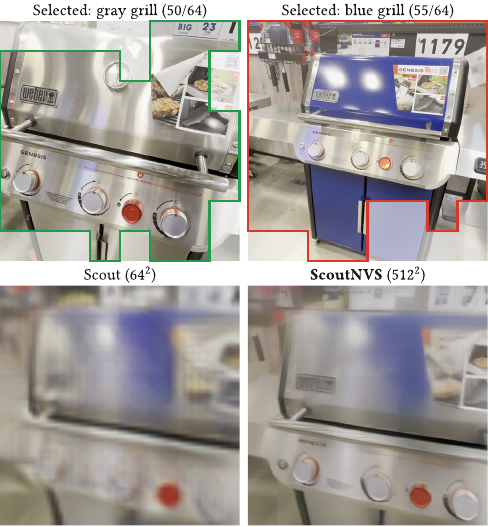}
  \caption{\textbf{Failure case.}
  When the camera moves between two similar grills, the scout selects regions of both the gray grill (green outline) and the blue grill (red outline).
  Both the $64^2$ scout and the $512^2$ high-res model then render a half-gray, half-blue lid.}
  \label{fig:supp_failure}
\end{figure}

\Cref{fig:supp_failure} shows a typical failure of ScoutNVS.
When the stream contains several similar objects, the scout can select regions of the wrong object along with the right one; here, regions of a blue grill and of a nearby silver-gray grill are composited.
The scout sees each frame at $64{\times}64$ pixels, where similar objects are hard to tell apart.
The high-res model cannot correct the selection, since top-$K$ selection is not differentiable and passes no gradient to the scout, so it reproduces the failure and renders a half-blue, half-gray grill.
Over a longer stream, the grill appears to switch from blue to gray and back.
Making the token selection differentiable, or giving the high-res model the scout features, could reduce such errors.

\section{Ablations}
\label{sec:supp_abl}

\subsection{High-Res Initialization}
\label{sec:supp_hr_init}
The high-res model shares the scout's architecture, so it can start from the scout's weights, which already render the target at low resolution, instead of from a random initialization.
\Cref{tab:supp_abl}a compares the two with the scout frozen, which keeps the selection and the block masks fixed during Stage~2.
Starting from the scout's weights improves PSNR by 1.7 to 2.3\,dB, and the gain grows with $N$.
We also fine-tune the scout jointly with the high-res model after copying its weights, with an additional reconstruction loss on the scout's rendering.
The jointly fine-tuned model is slightly better, by at most 0.3\,dB in PSNR.
However, joint fine-tuning was unstable in some of our runs, so we opted to keep the scout frozen in the paper for simplicity.

\providecommand{\first}[1]{\textbf{#1}}
\providecommand{\second}[1]{\underline{#1}}
\ifdefined\supablA\else\newlength{\supablA}\newlength{\supablB}\fi

\begin{table}[t]
\centering
\caption{\textbf{Ablations of training choices.}
Next-frame setting of \cref{tab:long_nvs_last} on ScanNet++.
128, 256, and 512 frames: $N$, with the full model, except in (b), which evaluates the scout alone at $64^2$ against the downsampled target.
(a) The high-res model starts from random weights or from the scout's weights, with the scout frozen or jointly fine-tuned; Stage~2 runs for 50k steps in every row.
(b) Number of observed frames that each training clip keeps.
(c) SpatialVID clips used in training: all, the static ones (zero dynamic ratio), or a random subset (same size).
(ours): default setting.}
\label{tab:supp_abl}
\setlength{\tabcolsep}{3pt}
\setlength{\aboverulesep}{0pt}
\setlength{\belowrulesep}{0pt}
\renewcommand{\arraystretch}{1.2}
\settowidth{\supablA}{\textbf{From scout (ours)}}
\settowidth{\supablB}{\textbf{Log-uniform (ours)}}
\ifdim\supablB>\supablA\setlength{\supablA}{\supablB}\fi
\resizebox{\linewidth}{!}{%
\begin{tabular}{p{\supablA} ccc ccc ccc}
\multicolumn{10}{c}{\textbf{(a)} High-res initialization} \\
\toprule
& \multicolumn{3}{c}{128 frames} & \multicolumn{3}{c}{256 frames} & \multicolumn{3}{c}{512 frames} \\
\cmidrule(lr){2-4} \cmidrule(lr){5-7} \cmidrule(lr){8-10}
& PSNR$\uparrow$ & SSIM$\uparrow$ & LPIPS$\downarrow$ & PSNR$\uparrow$ & SSIM$\uparrow$ & LPIPS$\downarrow$ & PSNR$\uparrow$ & SSIM$\uparrow$ & LPIPS$\downarrow$ \\
\midrule
Random                       & 20.90 & 0.814 & 0.308 & 20.76 & 0.799 & 0.303 & 20.50 & 0.773 & 0.337 \\
\textbf{From scout (ours)}   & \second{22.56} & \first{0.872} & \second{0.230} & \second{22.83} & \first{0.866} & \first{0.219} & \second{22.76} & \second{0.856} & \second{0.243} \\
From scout, joint            & \first{22.57} & \second{0.871} & \first{0.229} & \first{22.99} & \first{0.866} & \first{0.219} & \first{23.03} & \first{0.859} & \first{0.238} \\
\bottomrule
\end{tabular}%
}

\vspace{8pt}
\resizebox{\linewidth}{!}{%
\begin{tabular}{p{\supablA} ccc ccc ccc}
\multicolumn{10}{c}{\textbf{(b)} View dropout} \\
\toprule
& \multicolumn{3}{c}{128 frames} & \multicolumn{3}{c}{256 frames} & \multicolumn{3}{c}{512 frames} \\
\cmidrule(lr){2-4} \cmidrule(lr){5-7} \cmidrule(lr){8-10}
& PSNR$\uparrow$ & SSIM$\uparrow$ & LPIPS$\downarrow$ & PSNR$\uparrow$ & SSIM$\uparrow$ & LPIPS$\downarrow$ & PSNR$\uparrow$ & SSIM$\uparrow$ & LPIPS$\downarrow$ \\
\midrule
None                         & 23.63 & 0.905 & 0.126 & 22.35 & 0.862 & 0.145 & 21.76 & 0.796 & 0.206 \\
Uniform                      & \second{24.08} & \first{0.914} & \first{0.113} & \first{24.30} & \second{0.911} & \first{0.091} & \second{23.44} & \second{0.865} & \second{0.131} \\
\textbf{Log-uniform (ours)}  & \first{24.11} & \second{0.911} & \second{0.116} & \second{24.19} & \first{0.915} & \second{0.092} & \first{23.60} & \first{0.873} & \first{0.130} \\
\bottomrule
\end{tabular}%
}

\vspace{8pt}
\resizebox{\linewidth}{!}{%
\begin{tabular}{p{\supablA} ccc ccc ccc}
\multicolumn{10}{c}{\textbf{(c)} SpatialVID clips} \\
\toprule
& \multicolumn{3}{c}{128 frames} & \multicolumn{3}{c}{256 frames} & \multicolumn{3}{c}{512 frames} \\
\cmidrule(lr){2-4} \cmidrule(lr){5-7} \cmidrule(lr){8-10}
& PSNR$\uparrow$ & SSIM$\uparrow$ & LPIPS$\downarrow$ & PSNR$\uparrow$ & SSIM$\uparrow$ & LPIPS$\downarrow$ & PSNR$\uparrow$ & SSIM$\uparrow$ & LPIPS$\downarrow$ \\
\midrule
\textbf{All (ours)}          & \first{23.33} & \first{0.885} & \first{0.211} & \first{23.72} & \first{0.878} & \first{0.200} & \first{23.71} & \first{0.873} & \first{0.219} \\
Static                       & 21.92 & 0.874 & 0.227 & 21.98 & 0.869 & 0.213 & 22.39 & \second{0.863} & 0.232 \\
Random                       & \second{23.27} & \second{0.882} & \second{0.213} & \second{23.33} & \second{0.875} & \second{0.206} & \second{23.32} & 0.862 & \second{0.228} \\
\bottomrule
\end{tabular}%
}
\vspace{-3mm}
\end{table}

\subsection{View Dropout}
\label{sec:supp_view_dropout}
\Cref{tab:supp_abl}b compares how many observed frames each training clip keeps: all of them (None), a number drawn uniformly, or a number drawn log-uniformly (ours).
Log-uniform sampling draws small numbers more often than uniform sampling, so the model sees few, widely spaced views more often.
Without view dropout, the scout falls behind as $N$ grows, by 1.8\,dB at 256 and 512 frames.
Log-uniform and uniform sampling are on par, and log-uniform is slightly ahead at 128 and 512 frames.

\subsection{Dynamic Content in the Training Data}
\label{sec:supp_train_data}
SpatialVID contains moving objects, whereas ScoutNVS assumes a static scene.
\Cref{tab:supp_abl}c tests whether this dynamic content hurts: we replace SpatialVID with its static clips, or with a random subset of the same size, which separates the effect of the dynamic content from that of the smaller training set.
Static clips are those with a zero dynamic ratio in the SpatialVID metadata ($42{,}558$ clips, $1.0\%$ of our training windows).
They are 0.9 to 1.4\,dB worse than the random subset of the same size, so the dynamic content does not hurt, and removing it only makes the data less diverse.
The full data is best, and its lead over the random subset grows from 0.1\,dB at 128 frames to 0.4\,dB at 256 and 512 frames.

\subsection{Token Selection with Estimated Depth}
\label{sec:supp_depth_selection}

For frustum overlap (\cref{sec:supp_select_shared}), we back-project a $16{\times}16$ target grid at $(0.25,0.5,1,2,4)$ times the median camera distance.
We count points that project inside each context image, ignoring occlusions.
To test visibility, we instead project estimated context depths into the target with a shared $z$-buffer.
We select the four frames with the largest visible area or greedily pick 256 blocks, each covering the most unseen target pixels.

\begin{table}[t]
\centering
\caption{\textbf{Token selection with estimated depth.}
We fix \textsc{Config} E and select 256 blocks or four whole frames.
We average ScanNet++ PSNR (dB) over $N{=}256,512,1024$ for next and held-out frames and $N{=}16,64,256$ for recall. Held-out results use eight targets per scene.}
\label{tab:supp_depth_selection}
\setlength{\tabcolsep}{4pt}
\setlength{\aboverulesep}{0pt}
\setlength{\belowrulesep}{0pt}
\renewcommand{\arraystretch}{1.2}
\resizebox{\linewidth}{!}{%
\begin{tabular}{llccc}
\toprule
\addlinespace[2pt]
Selection & Depth & \shortstack{Next\\frame} & \shortstack{Held-out\\frames} & \shortstack{Long-range\\recall}\\
\midrule
\rowcolor{groupbg}
\multicolumn{5}{@{}l}{\textit{Whole frames}} \\
Frustum overlap & \na & 20.16 & 23.66 & 29.03\\
Visibility & MoGe-2 & 19.04 & 20.66 & 25.95\\
Visibility & VGGT-$\Omega$ & \second{23.09} & \second{25.27} & \second{29.61}\\
\midrule
\rowcolor{groupbg}
\multicolumn{5}{@{}l}{\textit{Individual blocks}} \\
Visibility & MoGe-2 & 18.80 & 19.89 & 22.99\\
Visibility & VGGT-$\Omega$ & 19.94 & 21.26 & 25.24\\
\textbf{Attention (ours)} & \na & \first{24.79} & \first{26.67} & \first{29.81}\\
\bottomrule
\end{tabular}%
}
\vspace{-3mm}
\end{table}

We use per-frame MoGe-2~\cite{wang2025moge2} depth or align offline \mbox{VGGT-$\Omega$}~\cite{wang2026vggt} estimates from 64-frame chunks to the input poses.
Without a depth model at inference, the scout leads \mbox{VGGT-$\Omega$} frame selection by 1.70\,dB on next frames, 1.40\,dB on held-out frames and 0.20\,dB on recall (\cref{tab:supp_depth_selection}).
The high-res model was trained on blocks selected by the scout, which may favor their spatial distribution.

\subsection{Excluding Early Observations}
\label{sec:supp_early_views}

At $K{=}256$, excluding the first observed frame or the first four-frame chunk from selection changes mean PSNR by at most 0.02\,dB on next and held-out frames (\cref{tab:supp_early_views}).

\begin{table}[t]
\centering
\caption{\textbf{Excluding early observations from selection.}
Mean PSNR (dB) for \textsc{Config} E on ScanNet++ over $N{=}256,512,1024$.
Held-out results use eight targets per scene. $\Delta$ is relative to selecting 256 blocks from all observations.}
\label{tab:supp_early_views}
\small
\setlength{\tabcolsep}{2pt}
\setlength{\aboverulesep}{0pt}
\setlength{\belowrulesep}{0pt}
\renewcommand{\arraystretch}{1.2}
\begin{tabular*}{\linewidth}{@{\extracolsep{\fill}}lcccc@{}}
\toprule
& \multicolumn{2}{c}{Next frame} & \multicolumn{2}{c}{Held-out frames}\\
\cmidrule(lr){2-3}\cmidrule(lr){4-5}
Excluded frames & PSNR$\uparrow$ & $\Delta$ & PSNR$\uparrow$ & $\Delta$\\
\midrule
None (ours) & 24.79 & \na & 26.67 & \na\\
First frame & \second{24.80} & $+0.01$ & 26.67 & $0.00$\\
First four frames & \first{24.81} & $+0.02$ & 26.67 & $+0.01$\\
\bottomrule
\end{tabular*}
\vspace{-3mm}
\end{table}

For recall ($N{=}16,64,256$), the earliest views are closest to the target. Mean PSNR falls from 29.81 to 27.33\,dB without the first view and to 22.94\,dB without the first chunk.

\section{Implementation Details}
\label{sec:supp_impl}

\subsection{Architecture}
\label{sec:supp_impl_arch}
ScoutNVS consists of two decoder-only transformers with the same architecture: the scout, which runs at $1/8$ of the output resolution, and the high-res model, which runs at full resolution.
Each has 24 layers with hidden size 768, 12 heads, and MLP size 3072.
Both use $8{\times}8$ patches, so at $512^2$ output a frame gives 64 scout tokens and 4{,}096 high-res tokens.
A frame is tokenized by concatenating its RGB patch with the patch of its per-pixel ray map in the camera frame, which depends only on the intrinsics, and projecting the result linearly; target frames have rays only.
Cameras enter attention through PRoPE~\cite{li2026cameras}: in each head, half of the channels are transformed by the token's lifted projection matrix, and the other half are rotated by 2D RoPE on the patch position.
Intrinsics and RoPE positions are in normalized device coordinates, so a scout token and the high-res tokens inside it have the same camera transform and nearby positions.
The RoPE wavelengths range from two scout patches to 8 NDC units and are shared by both models.
For the high-res model, the $8{\times}8$ high-res patches covered by one scout token are grouped into one block of 64 tokens, which is the unit of token selection and of block-sparse attention.
Observed frames attend chunk-causally in chunks of 4 frames.
The target attends to every observed token in its input and to itself, and no observed frame attends to the target.
An output layer maps each target token back to an RGB patch.

\subsection{Token Selection and Block-Sparse Attention}
\label{sec:supp_impl_sparse}
For a given target, the scout runs the target at low resolution against all observed frames.
\paragraph{Token selection.}
In every scout layer, we take the softmax attention of the target queries over the observed keys and sum it over the target queries.
Summing it further over all 12 heads and 24 layers gives one importance score per observed scout token.
We test how excluding early observations affects selection in \cref{sec:supp_early_views}.
We keep the $K$ observed tokens with the highest scores and drop the rest before high-res tokenization, so only the $64K$ high-res tokens of the kept blocks, plus the 4{,}096 target tokens, enter the high-res model.
When the observed frames have at most $K$ scout tokens, nothing is dropped.
Selection is done once per target, so the high-res cost depends on $K$, not on the number of observed frames.
\paragraph{Block-sparse attention.}
Each high-res layer $\ell$ attends sparsely at the block level, using the scout's attention logits of the same layer $\ell$.
For every query block and head, we take the softmax over the valid key blocks and keep the fewest blocks whose attention mass reaches $p{=}0.7$, with the count clipped to $[8, 128]$.
The chunk-causal mask is applied before the softmax, so only valid key blocks can be selected.
The masks are computed from the scout logits restricted to the kept tokens, and are evaluated over $8{\times}8$-patch blocks with a custom FlashAttention-style kernel that we wrote in Pallas\footnote{\url{https://docs.jax.dev/en/latest/pallas/gpu/index.html}} for H100 GPUs.
The kernel converts each block mask into a sorted list of active key blocks per query block and iterates only over those, skipping inactive blocks instead of masking them.
Its backward pass uses separate $dQ$ and $dK/dV$ kernels.

\restoreSuppTopCount
\subsection{Training}
\label{sec:supp_impl_train}
Hyperparameters are listed in \cref{tab:supp_hparams}.
Both stages train on 65-frame windows mixed from SpatialVID~\cite{wang2026spatialvid}, DL3DV~\cite{ling2024dl3dv}, and RealEstate10K~\cite{zhou2018stereo} with weights 0.65 / 0.30 / 0.05.
A window is 65 distinct frames drawn uniformly at random from a clip and kept in temporal order, so the spacing between them varies, with an average of about the clip length divided by 65.
SpatialVID cameras are predicted by VGGT-$\Omega$~\cite{wang2026vggt}, while DL3DV and RealEstate10K use their released cameras.
SpatialVID frames get a $512^2$ center crop at native resolution, and DL3DV and RealEstate10K frames get the largest center square.
Frames are then resized to the training resolution, and cameras are normalized over each window.
\paragraph{Stage~1.}
The scout is trained from random initialization at $64^2$ for 100k steps.
Each window holds out 8 targets, which are decoded in one pass with a mask that keeps them from attending to each other, and the remaining 57 frames are observed.
With view dropout, we keep all 57 observed frames with probability 0.2, and otherwise $k \in [2, 57]$ uniformly chosen frames, with $k$ drawn log-uniformly.
The loss is the L2 loss plus a VGG-19 perceptual loss with weight $\lambda$.
\paragraph{Stage~2.}
The high-res model is initialized from the scout weights and trained at $512^2$ for 200k steps with the scout frozen.
Each window holds out one target and observes the other 64 frames, with the same view dropout as in Stage~1.
At every step, $K$ is drawn from $\{128, 256, 384, 512, 768\}$, so a single model covers a range of token budgets.
The L2 and perceptual losses are applied to the high-res output only.

\begin{table}[t]
\centering
\caption{\textbf{Training hyperparameters.}
Stage~1 trains the scout, and Stage~2 trains the high-res model with the scout frozen.
$\lambda$ weights the perceptual loss.}
\label{tab:supp_hparams}
\small
\setlength{\tabcolsep}{3pt}
\setlength{\aboverulesep}{0pt}
\setlength{\belowrulesep}{0pt}
\renewcommand{\arraystretch}{1.2}
\resizebox{\linewidth}{!}{%
\begin{tabular}{@{}lcc@{}}
\toprule
& Stage~1 & Stage~2 \\
& Scout & High-res model \\
\midrule
Resolution & $64^2$ & $512^2$ \\
Patch size & $8{\times}8$ & $8{\times}8$ \\
Frames per clip & 65 & 65 \\
Observed frames & 2--57 (view dropout) & 2--64 (view dropout) \\
Targets per clip & 8 & 1 \\
Selected tokens $K$ & -- & $\{128, 256, 384, 512, 768\}$ \\
Initialization & Random & Scout weights \\
\midrule
Steps & 100k & 200k \\
Batch size & 512 & 128 \\
Optimizer & \multicolumn{2}{c}{AdamW ($\beta_1{=}0.9$, $\beta_2{=}0.95$)} \\
Weight decay & \multicolumn{2}{c}{0.05} \\
Gradient clipping & \multicolumn{2}{c}{1.0} \\
Schedule & \multicolumn{2}{c}{Cosine} \\
Peak learning rate & $4{\times}10^{-4}$ & $2{\times}10^{-4}$ \\
Warmup steps & 3k & 2k \\
$\lambda$ & \multicolumn{2}{c}{0.0625} \\
GPUs & \multicolumn{2}{c}{64 H100} \\
Training time & 1.6 days & 2.3 days \\
\bottomrule
\end{tabular}%
}
\vspace{-3mm}
\end{table}

\subsection{Inference}
\label{sec:supp_impl_infer}
Frames are observed online in chunks of 4.
For each new chunk, the scout appends its queries, keys, and values to a KV cache; observing a frame costs only a low-resolution forward pass.
To render a target, the scout runs the target query against the cache, which yields the importance scores and the logits of the target blocks; the logits between observed blocks come from their cached queries and keys.
The selected $K$ blocks are then tokenized at high resolution and rendered by the high-res model with block-sparse attention.
We use $K{=}256$ throughout unless stated otherwise, so the high-res model sees at most $256 \times 64 = 16{,}384$ observed tokens regardless of the stream length.
Cameras are normalized over the whole test sequence, as for the baselines (\cref{sec:supp_cam_norm}).

\section{Baseline Details}
\label{sec:supp_baselines}

\subsection{Training}
All baselines except tttLRM are retrained on the same data at $512{\times}512$ (\cref{tab:long_nvs_last}): 65-frame windows from SpatialVID, DL3DV, and RealEstate10K with weights 0.65 / 0.30 / 0.05, the same mix as ScoutNVS.
Unless noted, every run uses 64 H100 GPUs with one window per GPU (batch size 64), AdamW ($\beta_1{=}0.9$, $\beta_2{=}0.95$, weight decay 0.05), and gradient clipping at 1.0.
Each method uses as many of the 65 frames of a window as fit in memory with one window per GPU.
Each method keeps the loss and learning-rate schedule of its paper (\cref{tab:supp_baseline_hparams}).
Dense attention uses FlashAttention~\cite{dao2022flashattention}, except the intra-view self-attention of Efficient-LVSM$^\dagger$, which uses the standard XLA kernel with the same math.
\paragraph{Training targets.}
A training window of $T$ frames is split into blocks of 8 frames.
In each block, one frame drawn uniformly at random is the target, and the rest are context, grouped into chunks of $C{=}4$.
The target of block $k$ sees the context of blocks $0,\dots,k$ only, and targets never attend to each other; for $T{=}65$ this gives 57 context frames and 8 targets per window.
The $T$ frames are a random sorted subset of the 65-frame window, redrawn at every step, when a method cannot fit all 65 frames.
Offline methods (\cref{tab:long_nvs_middle}) instead use $\lfloor T/8 \rfloor$ random targets, each rendered from all other frames of the window.

\paragraph{Per-method notes.}
For Efficient-LVSM$^\dagger$, we add REPA~\cite{yu2024representation} as in its paper: layer 3 of the model is aligned with block 8 of a frozen DINOv3 ViT-B/16 with weight 0.5.
FSM follows its resolution-scaling recipe: it is trained for 80k steps at $128^2$ (batch 256), initialized from the released LaCT $128^2$ checkpoint, and then fine-tuned at $512^2$ for 20k steps with a fresh optimizer.
For LaCT$^\dagger$ and FSM, the LPIPS term made gradient-norm skipping at $5{\times}$ the clipping threshold reject every step, so steps are skipped only above a norm of 100.

\begin{table}[t]
\centering
\caption{\textbf{Training hyperparameters of the baselines.}
All runs use $512^2$ (FSM: after $128^2$ pre-training), 64 H100 GPUs, AdamW, and our data mix.
Frames: training frames out of the 65-frame window.
Perc.: VGG perceptual loss; LPIPS starts at step 5k for LaCT$^\dagger$.}
\label{tab:supp_baseline_hparams}
\small
\setlength{\tabcolsep}{3pt}
\setlength{\aboverulesep}{0pt}
\setlength{\belowrulesep}{0pt}
\renewcommand{\arraystretch}{1.2}
\resizebox{\linewidth}{!}{%
\begin{tabular}{@{}lccccccc@{}}
\toprule
Method & Steps & Batch & Frames & Peak LR & Warmup & Schedule & Loss \\
\midrule
LVSM$^\dagger$ & 100k & 64 & 33 & $4{\times}10^{-4}$ & 2.5k & Cosine & L2 + 0.5 Perc. \\
Efficient-LVSM$^\dagger$ & 260k & 64 & 33 & $4{\times}10^{-4}$ & 2.5k & Constant & L2 + 0.5 Perc. + 0.5 REPA \\
LaCT$^\dagger$ & 100k & 64 & 65 & $4{\times}10^{-4}$ & 3k & Cosine & L2 + 1.0 LPIPS \\
FSM ($128^2$) & 80k & 256 & 65 & $1{\times}10^{-4}$ & 2.5k & Cosine & L2 + 0.5 LPIPS \\
FSM ($512^2$) & 20k & 64 & 65 & $5{\times}10^{-5}$ & 1k & Cosine & L2 + 0.5 LPIPS \\
Token memory & 100k & 64 & 65 & $4{\times}10^{-4}$ & 4k & Const.\,+\,cosine & L2 + 0.5 LPIPS \\
\midrule
LVSM (offline) & 100k & 64 & 17 & $4{\times}10^{-4}$ & 2.5k & Cosine & L2 + 0.5 Perc. \\
LaCT (offline) & 100k & 64 & 65 & $4{\times}10^{-4}$ & 3k & Cosine & L2 + 1.0 LPIPS \\
LagerNVS (offline) & 250k & 64 & 33 & $1{\times}10^{-4}$ & 3k & Cosine & L2 + 0.5 Perc. \\
\bottomrule
\end{tabular}}
\vspace{-3mm}
\end{table}

\subsection{Online Adaptation}
LVSM$^\dagger$, Efficient-LVSM$^\dagger$, and LaCT$^\dagger$ are offline methods that we adapt to the online setting, with chunks of $C{=}4$ frames as in ScoutNVS: the first two with chunk-causal attention, and LaCT$^\dagger$ with chunk-causal fast-weight updates.
FSM~\cite{ma2026fast} and Token memory are online by design and keep a fixed-size memory.
All methods are trained with ground-truth context and the same chunk-causal visibility as at test time: each context chunk sees all earlier chunks and itself, and a target sees the chunks observed before it.
\paragraph{LVSM$^\dagger$.}
Context and target tokens form one sequence with a chunk-causal mask.
At test time, each layer keeps a KV cache of all observed tokens; a new chunk attends to the cache and appends its keys and values, and a target attends to the whole cache.
The state therefore grows linearly with the number of observed frames.
\paragraph{Efficient-LVSM$^\dagger$.}
Context views are encoded independently by intra-view self-attention, and target tokens cross-attend to the context tokens of the same layer.
Since a view's keys and values for cross-attention depend only on that view, they are computed once per observed chunk and appended to a per-layer cache, which also grows linearly.
During training, each target cross-attends only to the context views that the chunk-causal visibility allows it to see.

\providecommand{\first}{}\providecommand{\second}{}
\renewcommand{\first}[1]{\textbf{#1}}
\renewcommand{\second}[1]{\underline{#1}}
\providecommand{\oom}{\textcolor{gray}{OOM}}
\definecolor{groupbg}{HTML}{F5F5F5}

\begin{table}[t]
\centering
\caption{\textbf{Official checkpoints and our retraining.}
ScanNet++.
Online methods follow the next-frame setting of \cref{tab:long_nvs_last}, and offline methods the held-out setting of \cref{tab:long_nvs_middle}; each method runs as in that table.
The paper uses the retrained models, trained on the same data as ScoutNVS, for every baseline except tttLRM, whose official checkpoint outperforms our retrained one.}
\label{tab:supp_official}
\setlength{\tabcolsep}{2.5pt}
\setlength{\aboverulesep}{0pt}
\setlength{\belowrulesep}{0pt}
\renewcommand{\arraystretch}{1.2}
\resizebox{\linewidth}{!}{%
\begin{tabular}{@{}c@{\hspace{4pt}}l ccc ccc ccc}
\toprule
& \multirow{2}{*}{Method} & \multicolumn{3}{c}{256 frames} & \multicolumn{3}{c}{512 frames} & \multicolumn{3}{c}{1024 frames} \\
\cmidrule(lr){3-5} \cmidrule(lr){6-8} \cmidrule(lr){9-11}
& & PSNR$\uparrow$ & SSIM$\uparrow$ & LPIPS$\downarrow$ & PSNR$\uparrow$ & SSIM$\uparrow$ & LPIPS$\downarrow$ & PSNR$\uparrow$ & SSIM$\uparrow$ & LPIPS$\downarrow$ \\
\midrule
\rowcolor{groupbg}
\multicolumn{11}{@{}l}{\textit{Online methods, next frame}} \\
\multirow{5}{*}{\rotatebox[origin=c]{90}{Official}}
& LVSM$^\dagger$
  & \oom{} & \oom{} & \oom{} & \oom{} & \oom{} & \oom{} & \oom{} & \oom{} & \oom{} \\
& Efficient-LVSM$^\dagger$
  & 12.81 & 0.629 & 0.625 & \oom{} & \oom{} & \oom{} & \oom{} & \oom{} & \oom{} \\
& LaCT$^\dagger$
  & 10.50 & 0.035 & 0.826 & 10.27 & 0.036 & 0.821 & \oom{} & \oom{} & \oom{} \\
& FSM
  & 12.95 & 0.547 & 0.678 & 12.16 & 0.407 & 0.725 & 12.26 & 0.360 & 0.705 \\
& tttLRM
  & 16.56 & 0.701 & 0.473 & \oom{} & \oom{} & \oom{} & \oom{} & \oom{} & \oom{} \\
\cmidrule(lr){1-11}
\multirow{5}{*}{\rotatebox[origin=c]{90}{Retrained}}
& LVSM$^\dagger$
  & \oom{} & \oom{} & \oom{} & \oom{} & \oom{} & \oom{} & \oom{} & \oom{} & \oom{} \\
& Efficient-LVSM$^\dagger$
  & 18.52 & 0.752 & 0.307 & \oom{} & \oom{} & \oom{} & \oom{} & \oom{} & \oom{} \\
& LaCT$^\dagger$
  & 14.85 & 0.658 & 0.527 & 13.31 & 0.606 & 0.598 & 13.41 & 0.616 & 0.623 \\
& FSM
  & 14.36 & 0.413 & 0.718 & 12.52 & 0.358 & 0.751 & 11.65 & 0.317 & 0.758 \\
& tttLRM
  & 16.53 & 0.703 & 0.535 & \oom{} & \oom{} & \oom{} & \oom{} & \oom{} & \oom{} \\
\midrule
\rowcolor{groupbg}
\multicolumn{11}{@{}l}{\textit{Offline methods, held-out frames}} \\
\multirow{3}{*}{\rotatebox[origin=c]{90}{\small Official}}
& LVSM
  & 17.44 & 0.700 & 0.457 & 15.43 & 0.626 & 0.560 & \oom{} & \oom{} & \oom{} \\
& LagerNVS
    & 18.78 & 0.707 & 0.315 & 16.36 & 0.656 & 0.403 & \oom{} & \oom{} & \oom{} \\
& LaCT
  & 22.76 & 0.900 & 0.197 & \oom{} & \oom{} & \oom{} & \oom{} & \oom{} & \oom{} \\
\cmidrule(lr){1-11}
\multirow{3}{*}{\rotatebox[origin=c]{90}{\small Retrained}}
& LVSM
  & 23.10 & 0.916 & 0.187 & 22.56 & 0.886 & 0.224 & \oom{} & \oom{} & \oom{} \\
& LagerNVS
  & 19.11 & 0.744 & 0.331 & 17.64 & 0.698 & 0.398 & \oom{} & \oom{} & \oom{} \\
& LaCT
  & 22.45 & 0.883 & 0.174 & \oom{} & \oom{} & \oom{} & \oom{} & \oom{} & \oom{} \\
\bottomrule
\end{tabular}%
}
\vspace{-3mm}
\end{table}

\providecommand{\first}{}\providecommand{\second}{}
\renewcommand{\first}[1]{\textbf{#1}}
\renewcommand{\second}[1]{\underline{#1}}
\providecommand{\oom}{\textcolor{gray}{OOM}}
\begin{table*}[t]
\centering
\caption{\textbf{Comparison with ReCoSplat.}
Frame $N$ is rendered at $224{\times}224$ from the first $N{-}1$ frames, observed in order, as in \cref{tab:long_nvs_last}.
ReCoSplat~\cite{cheng2026recosplat} uses its public checkpoint, trained at $224{\times}224$.
ScoutNVS renders at $512^2$, and its renderings and the ground truth are downsampled to $224{\times}224$ (antialiased Lanczos).}
\label{tab:supp_recosplat}
\setlength{\tabcolsep}{2.5pt}
\setlength{\aboverulesep}{0pt}
\setlength{\belowrulesep}{0pt}
\renewcommand{\arraystretch}{1.2}
\resizebox{\textwidth}{!}{%
\begin{tabular}{l !{\vrule width 0.8pt} ccc ccc !{\vrule width 0.8pt} ccc ccc !{\vrule width 0.8pt} ccc ccc ccc}
\toprule
\multirow{3}{*}{Method} & \multicolumn{6}{c!{\vrule width 0.8pt}}{\textbf{RealEstate10K}} &
\multicolumn{6}{c!{\vrule width 0.8pt}}{\textbf{DL3DV}} &
\multicolumn{9}{c}{\textbf{ScanNet++}} \\
\cmidrule(lr){2-7} \cmidrule(lr){8-13} \cmidrule(lr){14-22}
& \multicolumn{3}{c}{64 frames} & \multicolumn{3}{c!{\vrule width 0.8pt}}{128 frames} &
\multicolumn{3}{c}{64 frames} & \multicolumn{3}{c!{\vrule width 0.8pt}}{128 frames} &
\multicolumn{3}{c}{256 frames} & \multicolumn{3}{c}{512 frames} & \multicolumn{3}{c}{1024 frames} \\
\cmidrule(lr){2-4} \cmidrule(lr){5-7} \cmidrule(lr){8-10} \cmidrule(lr){11-13} \cmidrule(lr){14-16} \cmidrule(lr){17-19} \cmidrule(lr){20-22}
& PSNR$\uparrow$ & SSIM$\uparrow$ & LPIPS$\downarrow$ & PSNR$\uparrow$ & SSIM$\uparrow$ & LPIPS$\downarrow$ & PSNR$\uparrow$ & SSIM$\uparrow$ & LPIPS$\downarrow$ & PSNR$\uparrow$ & SSIM$\uparrow$ & LPIPS$\downarrow$ & PSNR$\uparrow$ & SSIM$\uparrow$ & LPIPS$\downarrow$ & PSNR$\uparrow$ & SSIM$\uparrow$ & LPIPS$\downarrow$ & PSNR$\uparrow$ & SSIM$\uparrow$ & LPIPS$\downarrow$ \\
\midrule
ReCoSplat
  & 24.39 & 0.865 & 0.129 & 21.68 & 0.791 & 0.216 & 20.99 & 0.701 & 0.238 & 21.13 & 0.710 & 0.231 & 17.97 & 0.705 & 0.363 & 16.70 & 0.614 & 0.461 & 15.77 & 0.545 & 0.531 \\
\textbf{ScoutNVS (Ours)}
  & \first{39.46} & \first{0.987} & \first{0.018} & \first{37.65} & \first{0.980} & \first{0.028} & \first{25.61} & \first{0.846} & \first{0.136} & \first{29.63} & \first{0.906} & \first{0.083} & \first{24.42} & \first{0.907} & \first{0.129} & \first{24.42} & \first{0.896} & \first{0.152} & \first{26.37} & \first{0.888} & \first{0.142} \\

\bottomrule
\end{tabular}%
}
\vspace{-3mm}
\end{table*}

\paragraph{LaCT$^\dagger$.}
Each block applies per-view self-attention, a fast-weight SwiGLU layer, and an MLP.
For each observed chunk, the fast weights are first updated on the chunk's tokens with one Muon step and then applied to the chunk; a target applies the fast weights reached after its last visible chunk.
The state is the fast weights of each layer, whose size is fixed.
During training, the whole 65-frame window is processed in one call, with the fast weights still updated chunk by chunk in order, and gradients flow through this chain of updates.
In contrast, the offline LaCT updates its fast weights once on all context tokens and applies the result to every token.

{\widowpenalty=10000
\paragraph{FSM.}
FSM uses the LaCT network with the same per-chunk update and apply, with each update split into pieces of 8192 tokens, and adds elastic test-time training: each layer also carries a Fisher estimate and an exponential-moving-average anchor of its fast weights, and every update is pulled toward the anchor.\par}
\paragraph{Token memory.}
The memory is a fixed set of state tokens.
Each observed chunk is written into the state by a decoder in which state and frame tokens attend to each other, and the decoder's state output replaces the previous state.
A target is rendered by running the same decoder with target ray tokens against the state, whose output is then discarded.
During training, the state is carried across the chunks of a window with backpropagation through the whole chain.

\subsection{Token Memory}
Token memory adapts the recurrent token state of CUT3R~\cite{wang2025continuous} to posed NVS, following NSTM~\cite{elmieh2026online}.
Frames are encoded by a ViT with $8{\times}8$ patches (24 blocks, width 1024, 16 heads, 2D RoPE), and camera rays by separate two-block encoders for observed and target views, which take per-pixel ray origins and directions.
The decoder has 12 blocks with two streams, one for frame or ray tokens (width 1024) and one for the state (width 768).
In each block, every stream applies self-attention, cross-attention to the other stream, and an MLP.
The state has 768 learned tokens of dimension 768 (2.25\,MB in fp32), independent of the stream length.
A linear head maps each target token to an RGB patch.
The model has 619M parameters.

\subsection{tttLRM}
For tttLRM~\cite{Wang_2026_CVPR}, we use the official checkpoint, which outperforms our retrained model.
Its context frames are processed at its training resolution of $536{\times}960$: each frame is resized to $540{\times}960$ and center-cropped to $536{\times}960$, as in the official preprocessing, with the cameras adjusted accordingly.
The predicted Gaussians are rendered at $512{\times}512$ with the same target cameras and ground truth as for the other methods.

\begin{table}[t]
\centering
\caption{\textbf{Baselines trained with our recipe.}
PSNR (dB) with all context views for LVSM$^\dagger$. Held-out results use eight targets per scene. RE10K denotes RealEstate10K.}
\label{tab:supp_recipe}
\setlength{\tabcolsep}{2.5pt}
\setlength{\aboverulesep}{0pt}
\setlength{\belowrulesep}{0pt}
\renewcommand{\arraystretch}{1.2}
\resizebox{\linewidth}{!}{%
\begin{tabular}{l ccc ccc}
\toprule
& \multicolumn{3}{c}{64 frames} & \multicolumn{3}{c}{128 frames}\\
\cmidrule(lr){2-4}\cmidrule(lr){5-7}
Method & RE10K & ScanNet++ & DL3DV & RE10K & ScanNet++ & DL3DV\\
\midrule
\rowcolor{groupbg}
\multicolumn{7}{@{}l}{\textit{Next frame}}\\
LVSM$^\dagger$ + our recipe & 29.0 & \second{22.7} & \second{22.8} & \second{23.0} & \second{22.0} & \second{25.1}\\
FSM + our recipe & \second{33.4} & 20.7 & 22.2 & \second{23.0} & 18.9 & 20.2\\
\textbf{ScoutNVS (Ours)} & \first{36.4} & \first{24.6} & \first{23.9} & \first{35.2} & \first{23.3} & \first{26.9}\\
\midrule
\rowcolor{groupbg}
\multicolumn{7}{@{}l}{\textit{Held-out frames}}\\
LVSM$^\dagger$ + our recipe & \second{35.1} & \second{26.0} & \second{24.6} & \second{28.2} & \second{25.4} & \second{23.7}\\
FSM + our recipe & 24.6 & 20.2 & 19.8 & 20.4 & 17.9 & 18.1\\
\textbf{ScoutNVS (Ours)} & \first{38.2} & \first{27.3} & \first{26.3} & \first{37.3} & \first{26.8} & \first{25.9}\\
\bottomrule
\end{tabular}%
}
\vspace{-3mm}
\end{table}

\subsection{ReCoSplat}
\label{sec:supp_recosplat}
ReCoSplat~\cite{cheng2026recosplat} also updates a Gaussian scene as frames arrive, but its public checkpoint is trained at $224{\times}224$, so we compare with it separately, without retraining (\cref{tab:supp_recosplat}).
Both methods observe the same frames in the same order.
For ReCoSplat, every frame is center-cropped to the largest square and resized to $224{\times}224$, and frames are observed in chunks of $C{=}4$ as for the other methods, except that its first chunk has 8 frames, as in its training; with a first chunk of 4, its PSNR drops by about 2\,dB.
ScoutNVS renders at $512^2$, and its renderings and the ground truth are downsampled to $224{\times}224$ with an antialiased Lanczos filter.
ScoutNVS outperforms ReCoSplat on every dataset, by more than 4.5\,dB in PSNR, and on ScanNet++ its lead grows from 256 to 1024 frames.

\subsection{Official Checkpoints}
For each baseline with a public checkpoint, we compare the official checkpoint with our retrained model in our setting.
\Cref{tab:supp_official} covers the online methods in the next-frame setting and the offline methods in the held-out setting, on ScanNet++.
Apart from tttLRM, our retrained models outperform the official checkpoints, with three exceptions.
The official FSM is better in SSIM and LPIPS at every length and in PSNR at 1024 frames, but both FSM checkpoints stay below 15\,dB in PSNR.
The official offline LaCT is better in PSNR and SSIM but worse in LPIPS, and the official LagerNVS is better in LPIPS at 256 frames.
On ScanNet++, ScoutNVS outperforms every official checkpoint in \cref{tab:supp_official} on all three metrics.

\begin{table}[t]
\centering
\caption{\textbf{Training cost on 64 H100 GPUs.}
We measure GPU time from the training logs up to the last checkpoint used, excluding validation and pretraining.
Relative cost uses the total for both stages of ScoutNVS. We use the official tttLRM checkpoint.}
\label{tab:supp_training_cost}
\setlength{\tabcolsep}{3pt}
\setlength{\aboverulesep}{0pt}
\setlength{\belowrulesep}{0pt}
\renewcommand{\arraystretch}{1.06}
\resizebox{\linewidth}{!}{%
\begin{tabular}{lcrr}
\toprule
Method & Steps $\times$ batch & H100-hours$\downarrow$ & Relative$\downarrow$\\
\midrule
\rowcolor{groupbg}
\multicolumn{4}{@{}l}{\textit{Offline}}\\
LVSM & $100\mathrm{k}{\times}64$ & 12,820 & $2.1\times$\\
LaCT & $100\mathrm{k}{\times}64$ & \second{11,884} & \second{$2.0\times$}\\
LagerNVS & $250\mathrm{k}{\times}64$ & 20,006 & $3.3\times$\\
\midrule
\rowcolor{groupbg}
\multicolumn{4}{@{}l}{\textit{Online}}\\
LVSM$^\dagger$ & $100\mathrm{k}{\times}64$ & 14,452 & $2.4\times$\\
Efficient-LVSM$^\dagger$ & $260\mathrm{k}{\times}64$ & 17,551 & $2.9\times$\\
LaCT$^\dagger$ & $100\mathrm{k}{\times}64$ & 15,206 & $2.5\times$\\
FSM & $80\mathrm{k}{\times}256+20\mathrm{k}{\times}64$ & 13,654 & $2.3\times$\\
Token memory & $100\mathrm{k}{\times}64$ & 16,067 & $2.7\times$\\
\textbf{ScoutNVS (Ours)} & $100\mathrm{k}{\times}512+200\mathrm{k}{\times}128$ & \first{6,053} & $\mathbf{1.0}\boldsymbol{\times}$\\
\bottomrule
\end{tabular}%
}
\vspace{-3mm}
\end{table}

\subsection{Training Baselines with Our Recipe}
\label{sec:supp_recipe}

\Cref{sec:supp_select_shared} fixes the renderer and varies the selection.
Here we retrain LVSM$^\dagger$ with view dropout and PRoPE and FSM with view dropout alone, keeping the schedules in \cref{tab:supp_baseline_hparams}.
FSM uses fast-weight updates and has no cross-view attention for PRoPE.

ScoutNVS outperforms FSM with view dropout in every setting and leads \mbox{LVSM$^\dagger$ + our recipe} by 1.1--2.2\,dB on ScanNet++ and DL3DV (\cref{tab:supp_recipe}).
On RealEstate10K, using only the last eight frames raises next-frame PSNR for this baseline to 35.4\,dB at both lengths, just above ScoutNVS at 128 frames.

\begingroup
\advance\value{section} by 1\relax
\value{table}=0\relax
\begin{table*}[t]
\centering
\caption{\textbf{Camera normalization of the windowed variants.}
Next-frame setting of \cref{tab:long_nvs_last}.
Nine frames: the translations are divided by a scale computed from the eight frames that the variant attends to and the target, as in \cref{tab:long_nvs_last}.
Sequence: the scale is computed from the whole sequence, as for the other methods.}
\label{tab:supp_window_norm}
\setlength{\tabcolsep}{2.5pt}
\setlength{\aboverulesep}{0pt}
\setlength{\belowrulesep}{0pt}
\renewcommand{\arraystretch}{1.2}
\resizebox{\textwidth}{!}{%
\begin{tabular}{@{}ll !{\vrule width 0.8pt} ccc ccc !{\vrule width 0.8pt} ccc ccc !{\vrule width 0.8pt} ccc ccc ccc}
\toprule
\multirow{3}{*}{Method} & \multirow{3}{*}{Scale} & \multicolumn{6}{c!{\vrule width 0.8pt}}{\textbf{RealEstate10K}} &
\multicolumn{6}{c!{\vrule width 0.8pt}}{\textbf{DL3DV}} &
\multicolumn{9}{c}{\textbf{ScanNet++}} \\
\cmidrule(lr){3-8} \cmidrule(lr){9-14} \cmidrule(lr){15-23}
& & \multicolumn{3}{c}{64 frames} & \multicolumn{3}{c!{\vrule width 0.8pt}}{128 frames} &
\multicolumn{3}{c}{64 frames} & \multicolumn{3}{c!{\vrule width 0.8pt}}{128 frames} &
\multicolumn{3}{c}{256 frames} & \multicolumn{3}{c}{512 frames} & \multicolumn{3}{c}{1024 frames} \\
\cmidrule(lr){3-5} \cmidrule(lr){6-8} \cmidrule(lr){9-11} \cmidrule(lr){12-14} \cmidrule(lr){15-17} \cmidrule(lr){18-20} \cmidrule(lr){21-23}
& & PSNR$\uparrow$ & SSIM$\uparrow$ & LPIPS$\downarrow$ & PSNR$\uparrow$ & SSIM$\uparrow$ & LPIPS$\downarrow$ & PSNR$\uparrow$ & SSIM$\uparrow$ & LPIPS$\downarrow$ & PSNR$\uparrow$ & SSIM$\uparrow$ & LPIPS$\downarrow$ & PSNR$\uparrow$ & SSIM$\uparrow$ & LPIPS$\downarrow$ & PSNR$\uparrow$ & SSIM$\uparrow$ & LPIPS$\downarrow$ & PSNR$\uparrow$ & SSIM$\uparrow$ & LPIPS$\downarrow$ \\
\midrule
\multirow{2}{*}{LVSM$^\dagger$ w/ sliding window}
& Nine frames
  & 33.29 & 0.952 & 0.068 & 33.57 & 0.951 & 0.075 & 21.80 & 0.698 & 0.266 & 25.51 & 0.813 & 0.177 & 20.47 & 0.832 & 0.256 & 20.79 & 0.840 & 0.253 & 22.45 & 0.839 & 0.250 \\
& Sequence
  & 35.04 & 0.965 & 0.062 & 34.78 & 0.960 & 0.072 & 22.75 & 0.740 & 0.244 & 25.37 & 0.811 & 0.182 & 20.62 & 0.852 & 0.239 & 20.84 & 0.857 & 0.247 & 22.85 & 0.860 & 0.220 \\
\midrule
\multirow{2}{*}{LVSM$^\dagger$ w/ pose overlap}
& Nine frames
  & 32.82 & 0.941 & 0.081 & 33.07 & 0.939 & 0.092 & 21.87 & 0.699 & 0.275 & 24.82 & 0.787 & 0.211 & 20.50 & 0.830 & 0.265 & 19.89 & 0.810 & 0.314 & 16.48 & 0.744 & 0.449 \\
& Sequence
  & 34.35 & 0.952 & 0.076 & 33.90 & 0.946 & 0.090 & 22.37 & 0.721 & 0.266 & 24.71 & 0.786 & 0.212 & 20.27 & 0.827 & 0.273 & 19.78 & 0.806 & 0.318 & 16.30 & 0.734 & 0.458 \\
\midrule
\multirow{2}{*}{Efficient-LVSM$^\dagger$ w/ sliding window}
& Nine frames
  & 28.90 & 0.897 & 0.096 & 29.19 & 0.897 & 0.102 & 17.35 & 0.491 & 0.477 & 20.61 & 0.622 & 0.291 & 18.23 & 0.743 & 0.318 & 18.19 & 0.736 & 0.331 & 21.17 & 0.766 & 0.271 \\
& Sequence
  & 30.60 & 0.917 & 0.083 & 28.79 & 0.882 & 0.111 & 18.97 & 0.537 & 0.393 & 19.86 & 0.576 & 0.332 & 16.72 & 0.693 & 0.398 & 17.02 & 0.690 & 0.414 & 18.74 & 0.709 & 0.402 \\
\midrule
\multirow{2}{*}{Efficient-LVSM$^\dagger$ w/ pose overlap}
& Nine frames
  & 28.64 & 0.889 & 0.111 & 29.04 & 0.892 & 0.116 & 18.70 & 0.542 & 0.399 & 21.09 & 0.649 & 0.289 & 17.53 & 0.731 & 0.354 & 17.49 & 0.733 & 0.378 & 14.70 & 0.689 & 0.498 \\
& Sequence
  & 29.98 & 0.903 & 0.102 & 28.21 & 0.869 & 0.129 & 18.75 & 0.533 & 0.408 & 19.49 & 0.567 & 0.352 & 16.52 & 0.690 & 0.430 & 16.68 & 0.685 & 0.456 & 14.44 & 0.679 & 0.536 \\
\midrule
\textbf{ScoutNVS (Ours)}
& Sequence
  & 36.36 & 0.973 & 0.054 & 35.21 & 0.966 & 0.067 & 23.86 & 0.774 & 0.222 & 26.90 & 0.846 & 0.159 & 23.72 & 0.878 & 0.200 & 23.71 & 0.873 & 0.219 & 25.08 & 0.859 & 0.216 \\
\bottomrule
\end{tabular}%
}
\vspace{-3mm}
\end{table*}

\endgroup

\subsection{Training Cost}
\label{sec:supp_training_cost}

We train the scout at $64^2$, then freeze it and train the high-res model using only the selected context blocks (\cref{sec:supp_impl_train}).
Together the two stages use 6{,}053 H100-hours (\cref{tab:supp_training_cost}), 49\% fewer than offline LaCT, the least expensive baseline we trained.

\section{Evaluation Protocol}
\label{sec:supp_protocol}
\setcounter{table}{1} %

\subsection{Test Sequences}
Each test sequence has $N$ frames, built so that a larger $N$ extends the observed trajectory rather than sampling the same trajectory more densely.
Longer contexts therefore cover more of the scene and include frames that are far from the target in both time and space.
On RealEstate10K and DL3DV, each test scene is evenly subsampled to $128$ frames and the first $N$ form the sequence, so $N{=}64$ covers the first half of the $N{=}128$ trajectory at the same frame spacing.
RealEstate10K uses only the test scenes with at least $128$ frames (2{,}551 scenes).
On ScanNet++, the sequence is the first $N$ registered frames of each scene of the NVS validation split at $6$\,fps, so $N{=}256$, $512$, and $1024$ cover about $0.7$, $1.4$, and $2.8$ minutes of capture; scenes with fewer than $N$ registered frames are skipped, which leaves 49, 35, and 6 scenes.
On ScanNet (v2), the sequence is the first $N$ frames of each scan at the native 30\,fps, after dropping frames without a valid pose.
For $N{=}1024$ we use the validation scans with at least $N$ frames (230 scans).
Because no method is trained on ScanNet, we include training scans alongside validation scans for $N{=}2048$ and $4096$ (348 and 50 scans with at least $N$ frames), as few validation scans are that long.

\subsection{Target Frames}
In the next-frame setting (\cref{tab:long_nvs_last}), the first $N{-}1$ frames are observed in order, in chunks of $4$, and the $N$-th frame is the target.
In the held-out setting (\cref{tab:long_nvs_middle}), eight evenly spaced frames inside each window of $N$ frames are held out, namely frames $\mathrm{round}\bigl((j{+}1)N/9\bigr)$ for $j{=}0,\dots,7$, and online methods observe the other $N{-}8$ frames once, in order, before rendering the held-out frames.

\subsection{Camera Normalization}
\label{sec:supp_cam_norm}
All methods receive cameras that are re-centered to the mean camera pose and whose translations are divided by a scale, both computed from the poses of the whole sequence.
The exceptions are the windowed variants (w/ sliding window and w/ pose overlap), which compute this normalization from the nine frames they see: the eight frames they attend to and the target.
The selection strategies of \cref{tab:abl_main_dl3dv128}a and \cref{sec:supp_select_shared,sec:supp_select_full}, including Recent and Frustum overlap, use the sequence-wide normalization, as ScoutNVS does.
\Cref{tab:supp_window_norm} compares the two for the windowed variants in the next-frame setting of \cref{tab:long_nvs_last}.
Neither normalization is consistently better for these variants: the sequence-wide one helps all of them on RealEstate10K with 64 frames, but lowers all of them on DL3DV with 128 frames and all but LVSM$^\dagger$ w/ sliding window on ScanNet++.
With either normalization, ScoutNVS outperforms all of them.

\subsection{Metrics and Timing}
\label{sec:supp_metrics}
We report PSNR, SSIM~\cite{wang2004image}, and LPIPS~\cite{zhang2018unreasonable}.
For temporal consistency (\cref{sec:supp_temporal}), tLP~\cite{chu2020learning} is the mean of $\bigl|\mathrm{LPIPS}(\hat I_t,\hat I_{t-1})-\mathrm{LPIPS}(I_t,I_{t-1})\bigr|$ over consecutive frames, where $\hat I_t$ and $I_t$ are the rendered and ground-truth frames.
Latency is the time to render one target plus a quarter of the time to observe a chunk of four frames, that is, the time per frame when every frame of the stream is rendered.
All speed and memory measurements use a single 80\,GB H100 with batch size 1.
Each timing is the median of 3 runs after one warm-up run that excludes compilation, and memory is the peak device memory reported by JAX.

\subsection{Sparse-View Setting}
For the sparse-view comparison (\cref{tab:sparse_view}), we follow the standard splits: on RealEstate10K, the pixelSplat~\cite{charatan2024pixelsplat} test split with 2 context views and its target views; on DL3DV, the benchmark split with 4 context views, where every target is rendered from all context views.
All methods use the same $512{\times}512$ center crops as in the long-sequence settings.

\end{document}

%% file: sec/0_abstract.tex
\vspace{3mm}
\begin{abstract}

Online novel view synthesis (NVS) renders a scene from a synthetic viewpoint using only the frames observed so far.
When a camera operates continuously (e.g., AR/VR headsets or mobile robots) this context can grow long.
Each new frame may reveal surfaces that were previously occluded.
Most methods often struggle to efficiently incorporate this new information.
They either sacrifice detail by packing new observations into a fixed-size world state, or sacrifice runtime performance by growing the state.
Each target view only needs a tiny portion of the context to render properly.
We present ScoutNVS, a near-real-time streaming novel-view synthesis model, to exploit this property.
A low-resolution streaming ``scout" processes every frame, and its attention pattern is used to select the regions of stored frames from which a high-resolution model renders the target view.
With a fixed number of selected regions, the cost of high-resolution rendering does not grow with the context length.
Experiments show that ScoutNVS keeps improving as the context grows and recovers content observed hundreds of frames ago, while rendering in near real time (25--30 FPS, $512^2$).
These results suggest that long context helps view synthesis, if the model knows where to look.
\vspace{-4mm}
\end{abstract}

%% file: sec/1_intro.tex
\section{Introduction}

\begin{figure}[t]
  \centering
  \includegraphics[width=0.9\linewidth]{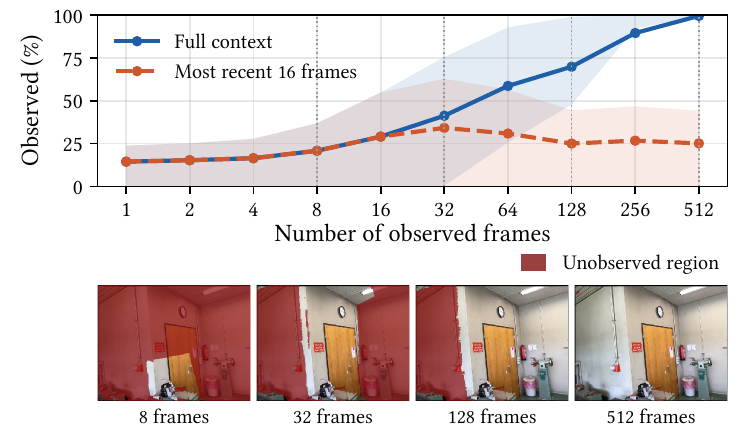}
  \vspace{-2mm}
  \caption{\textbf{Longer context is helpful.}
Fraction of target pixels seen in at least one observed frame (mean and interquartile range over 35 ScanNet++~\cite{yeshwanth2023scannet++} scenes).
Coverage keeps growing with the context, while the 16 most recent frames saturate near 30\%.
Bottom: unobserved regions (red) in a representative scene.}
  \label{fig:coverage}
  \vspace{-4mm}
\end{figure}

Online novel view synthesis (NVS) renders a scene from new viewpoints using only the frames observed so far~\cite{cheng2026recosplat,Wang_2026_CVPR} (\cref{fig:teaser}).
The reconstruction quality has the potential to improve with every frame the camera captures: each new frame can reveal surfaces that a later view will need (\cref{fig:coverage}).
A continuous video feed from a camera will grow the context over time.
This streaming pattern is common in AR/VR~\cite{gauglitz2014world,grauman2022ego4d,engel2023project}, mobile robots~\cite{patil2024radiance,hawes2017strands}, and other embodied agents~\cite{koh2021pathdreamer,majumdar2024openeqa,yang20253d}.

In practice, however, most methods either process the entire context at high resolution~\cite{charatan2024pixelsplat,chen2024mvsplat,zhang2024gs,ziwen2025long,jin2025lvsm,jia2026efficient,prestel2026rayder,zhuo2026streaming}, which is slow and memory-intensive (\cref{fig:teaser}a, \cref{fig:efficiency}), or compress it into a fixed-size state~\cite{wang2025continuous,sun2024learning,zhang2026test,Wang_2026_CVPR,ma2026fast,jin2026zipmap,chen2026ttt3r} (\cref{fig:teaser}c), which cannot return the details of frames observed long ago~\cite{jelassi2024repeat,arora2024simple}.
In both cases, the model keeps a single representation of the context, with a tradeoff of \emph{detailed but expensive} or \emph{cheap but lossy}.

\begingroup
\setlength{\columnsep}{3mm}
\begin{wrapfigure}{r}{0.48\linewidth}
  \vspace{-4mm}
  \centering
  \includegraphics[width=\linewidth]{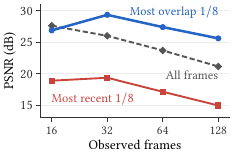}
  \vspace{-6mm}
  \caption{\textbf{Where to look matters.}
  A public LVSM checkpoint on RealEstate10K renders from $1/8$ of the frames.
  From 32 frames on, a well-chosen $1/8$ even beats all frames.}
  \label{fig:what_to_keep}
  \vspace{-5mm}
\end{wrapfigure}
Beyond computational concerns, it is difficult to effectively use the context.
Only a few small subregions of each input frame are salient for reconstructing a given target.
Models that attend to the entire context (\cref{fig:teaser}a) bury these parts among irrelevant frames, which can potentially degrade reconstruction quality (\cref{fig:what_to_keep}).
On the other hand, models that keep only recent frames~\cite{xiao2024efficient} (\cref{fig:teaser}b) discard valuable information that lies far in the past.
The renderer should instead draw only on the parts that each target needs in full detail.
\par\endgroup

Training is also challenging, as the train step grows with the number of frames.
Models that process the context at high resolution can therefore be trained only on short inputs.
Models with cheaper representations avoid this limit, but the long clips they are trained on introduce another problem: temporally-adjacent frames are very similar, so a model can learn to copy the input views next to the target view instead of learning the 3D nature of the scene (\cref{fig:view_dropout}a).
Even if this shortcut is avoided, the camera poses provided to the model are in a world frame fixed at the start of the stream, so on a long stream it sees poses unlike those in its training clips (\cref{sec:long_streams}).
As a result, naive training does not reliably teach a model to draw on a long context, so a longer context at test time may not be helpful.

Our goal is a model that keeps improving reconstruction quality as the context grows without forgetting old observations.
To this end, we introduce \textbf{ScoutNVS}, an online NVS model that keeps two representations of the context: a cheap one to process in full, and a detailed one to render from (\cref{fig:overview}).
A low-resolution \emph{scout} keeps every observed frame in its KV cache, with $64\times$ fewer tokens per frame, and the frames themselves are stored as RGB (\cref{sec:explicit_memory}).
The scout's attention measures how much each cached token contributes to rendering a target.
ScoutNVS keeps the cached tokens that receive the most attention from the target's queries, reads the $64{\times}64$-pixel region of the stored frame that each of them covers at full resolution, and renders the target from only these regions with a high-resolution model.
With a fixed number of selected regions, the cost of high-resolution rendering does not grow with the stream, but is dominated by dense attention, in which every region of the target attends to all selected regions.
A block-sparse attention mask derived from the scout lets each region of the target attend only to the regions it needs, further improving runtime performance.

To teach the scout to draw on a long context, we train it with view dropout, which keeps a random subset of each clip so that near-duplicate neighbors are rare and context lengths vary.
The scout encodes camera poses with PRoPE~\cite{li2026cameras}, which uses only relative poses, so at any point in the stream it sees the context from the target's viewpoint (\cref{sec:long_streams}).
\Cref{tab:roadmap} builds ScoutNVS from a streaming baseline step by step.
On sequences of up to 1024 frames, ScoutNVS outperforms online baselines by up to 3.2\,dB in PSNR while rendering in near real time (25 to 30\,FPS), and at 128 frames it is $23\times$ faster than streaming LVSM~\cite{jin2025lvsm} with a full-resolution KV cache, which runs out of memory beyond that (\cref{tab:long_nvs_last}, \cref{fig:efficiency}).
With sparse views, it also outperforms offline baselines trained on the same data (\cref{tab:sparse_view}).

Our contributions are summarized as follows:
\begin{itemize}
\item We propose a dual-resolution architecture designed for long-context near-real-time online NVS: a low-resolution scout covers the whole context and decides where to look, and a high-resolution model renders from only those regions.
\item We introduce a training recipe that generalizes the scout across context lengths: view dropout varies the number and spacing of context frames, and a relative camera encoding frees it from the world frame.
\item We outperform online and offline methods on streams of up to 1024 frames across three datasets, while rendering in near real time.
\end{itemize}

%% file: sec/2_prior_works.tex
\vspace{-1mm}
\section{Related Work}
\label{sec:related}

\paragraph{Feed-forward novel view synthesis.}
NeRF~\cite{mildenhall2021nerf,barron2022mip,muller2022instant} and 3D Gaussian Splatting~\cite{kerbl20233d} optimize each scene offline.
Feed-forward methods instead predict novel views from input images, using projected image features~\cite{yu2021pixelnerf,wang2021ibrnet,chen2021mvsnerf,suhail2022generalizable}, per-pixel Gaussians~\cite{charatan2024pixelsplat,chen2024mvsplat,xu2025depthsplat,ye2025no,wang2024freesplat}, large reconstruction models~\cite{hong2024lrm,zhang2024gs,ziwen2025long}, or transformers with minimal 3D inductive bias~\cite{rombach2021geometry,sajjadi2022scene,sajjadi2023rust,jin2025lvsm}.
They process all input views together at high resolution, so their cost grows with the number of views, even in efficient variants~\cite{wang2026zpressor,jia2026efficient}, and most of them take only a few views at once.
Feed-forward 3D reconstruction, which regresses a 3D point for every pixel~\cite{wang2024dust3r,leroy2024grounding}, has been scaled to many views~\cite{wang2025vggt,wang2026pi,yang2025fast3r} and long sequences~\cite{deng2026vggt,cheng2026longstream,zhang2026loger}, but it predicts geometry rather than novel views.
We instead target novel view synthesis from a stream of unknown length.

\vspace{-3mm}
\paragraph{Streaming and memory.}
Methods that process a stream encode each frame once, as it arrives, and keep what they have seen in a memory, whose form sets both their cost and the detail they can recall.
Some cache the tokens of every past frame~\cite{zhuo2026streaming} or of selected keyframes~\cite{cabon2025must3r}, so their memory grows with the stream.
Spatial memories~\cite{wang20253d,wu2026point3r} and recurrent states~\cite{wang2025continuous,chen2026ttt3r} instead summarize past frames into a compact memory, which cannot return the exact pixels of frames observed long ago.
For NVS, online methods update static~\cite{cheng2026recosplat} or dynamic~\cite{wu2026streamsplat} Gaussian scenes as frames arrive, and test-time-training methods compress long contexts into fast weights~\cite{zhang2026test,Wang_2026_CVPR,ma2026fast}.
Video world models keep a state-space memory~\cite{po2025long} or store past frames and retrieve them by view overlap~\cite{xiao2026worldmem,yu2025context,li2025vmem}, whereas in ScoutNVS the scout's attention selects the regions each target needs.

\begin{figure}[t]
  \centering
  \includegraphics[width=\linewidth]{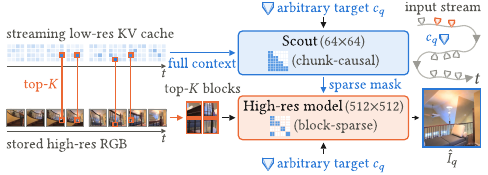}
      \caption{\textbf{Overview of ScoutNVS.}
  The scout keeps a low-res KV cache of the whole context, and every frame is stored as RGB.
  For an arbitrary target camera pose $c_q$, the scout's attention selects $K$ cached tokens, and the high-res model renders $\hat I_q$ with a block-sparse mask from the scout.}
  \label{fig:overview}
  \vspace{-5mm}
\end{figure}

\vspace{-3mm}
\paragraph{Sparse attention and KV selection.}
Sparse attention reduces the cost of long contexts by restricting each query to a subset of keys~\cite{child2019generating,zaheer2020big,jiang2024minference}, often chosen by block from a coarse summary of the keys~\cite{mohtashami2023landmark,xiao2024infllm,tang2024quest,lu2026moba,yuan2025native}.
KV selection methods instead select individual tokens by the attention they receive~\cite{zhang2023h2o,liu2023scissorhands,li2024snapkv} or their similarity to the query~\cite{wu2022memorizing}, and Twilight~\cite{lin2026twilight} replaces a fixed budget with top-$p$ selection.
Token pruning and merging in vision transformers likewise select tokens by the attention they receive from the class token~\cite{fayyaz2022adaptive} or merge similar ones~\cite{bolya2022token}.
All of them select from keys that the same model has computed for every token, whereas ScoutNVS selects with a separate low-resolution model and computes full-resolution tokens only for the selected regions.

\input{table/main_roadmap}

%% file: table/main_roadmap.tex
\definecolor{groupbg}{HTML}{F5F5F5}
\definecolor{lowresbg}{HTML}{FFF1DC}
\DeclareRobustCommand{\lowreskey}[1]{{\setlength{\fboxsep}{1pt}\colorbox{lowresbg}{\strut #1}}}
\definecolor{lowresfg}{HTML}{C0561B}
\DeclareRobustCommand{\lowresnum}[1]{\textcolor{lowresfg}{\textit{#1}}}
\definecolor{lowresgroupbg}{HTML}{FADFBE}  %

\providecommand{\cmark}{\textcolor{green!60!black}{\ding{51}}}
\providecommand{\xmark}{\textcolor{red!80!black}{\ding{55}}}
\providecommand{\oom}{\textcolor{gray}{OOM}}
\begin{table}[t]
  \centering
    \caption{\textbf{From a streaming baseline to ScoutNVS.}
  Each row changes one aspect of the row above: $+$ adds a component, $\to$ replaces one.
  \lowreskey{Shaded rows} render the target at $64^2$ and are evaluated against the ground truth downsampled to $64^2$ (antialiased Lanczos), so their \lowresnum{numbers} are not comparable to the other rows, which render it at $512^2$.
  ScanNet++: the last frame of a stream is rendered after observing the others in order.
  DL3DV: sparse input views, as in \cref{tab:sparse_view}.
  Cost: memory and latency to render one ScanNet++ target.
  @$N$: $N$ observed frames.
  \oom: out of memory on one 80\,GB GPU.}
  \vspace{-2mm}
  \label{tab:roadmap}
  \setlength{\tabcolsep}{3pt}
  \setlength{\aboverulesep}{0pt}
  \setlength{\belowrulesep}{0pt}
  \renewcommand{\arraystretch}{1.2}
  \resizebox{\columnwidth}{!}{%
  \begin{tabular}{l@{\hspace{4pt}}lcccccc}
    \toprule
    & \multirow{3}{*}{Configuration} & \multirow{3}{*}{Resolution} & \multicolumn{3}{c}{PSNR$\uparrow$} & \multicolumn{2}{c}{Cost @256} \\
    \cmidrule(lr){4-6} \cmidrule(lr){7-8}
    & & & \multicolumn{2}{c}{ScanNet++} & DL3DV & Mem.$\downarrow$ & Latency$\downarrow$ \\
    \cmidrule(lr){4-5} \cmidrule(lr){6-6}
    & & & @64 & @256 & @4 & (GB) & (ms) \\
    \midrule
    \rowcolor{groupbg}
    \multicolumn{8}{@{}l}{\textit{\S\ref{sec:setup}: Streaming baseline}} \\
    \multirow{2}{*}{\textbf{A}} & Streaming LVSM~\cite{jin2025lvsm}, frame causal & $512^2$ & 20.72 & \oom & 19.43 & \oom & \oom \\
               & Frame causal $\to$ chunk causal                 & $512^2$ & 21.34 & \oom & 21.30 & \oom & \oom \\
    \midrule
    \rowcolor{lowresgroupbg}
    \multicolumn{8}{@{}l}{\textit{\S\ref{sec:explicit_memory}: Dual-resolution memory of every frame}} \\
    \rowcolor{lowresbg}
    \textbf{B} & $\to$ Low-res scout memory                & $64^2$ & \lowresnum{24.58} & \lowresnum{21.24} & \lowresnum{21.51} & \lowresnum{2.02} & \lowresnum{4.2} \\
    \rowcolor{lowresgroupbg}
    \multicolumn{8}{@{}l}{\textit{\S\ref{sec:long_streams}: Generalizing across context lengths}} \\
    \rowcolor{lowresbg}
    \textbf{C} & + View dropout                            & $64^2$ & \lowresnum{24.04} & \lowresnum{22.84} & \lowresnum{22.80} & \lowresnum{2.02} & \lowresnum{4.2} \\
    \rowcolor{lowresbg}
    \textbf{D} & Pl\"{u}cker $\to$ PRoPE                    & $64^2$ & \lowresnum{24.70} & \lowresnum{24.19} & \lowresnum{24.55} & \lowresnum{1.92} & \lowresnum{4.1} \\
    \midrule
    \rowcolor{groupbg}
    \multicolumn{8}{@{}l}{\textit{\S\ref{sec:hr_on_demand}: High resolution on demand}} \\
    \textbf{E} & + High-res model (token selection)     & $512^2$ & 24.60 & 23.85 & 23.27 & 3.04 & 80.4 \\
    \textbf{F} & + Block-sparse attention               & $512^2$ & 24.50 & 23.72 & 23.03 & 3.04 & 34.0 \\
    \bottomrule
  \end{tabular}%
  }
  \vspace{-2mm}
\end{table}

%% file: sec/4_method.tex
\vspace{-2mm}
\section{Scaling Online NVS to Long Contexts}
\label{sec:method}

Our goal is online NVS that draws on the whole context and still renders at $512^2$ in near real time.
We start from a streaming LVSM~\cite{jin2025lvsm} (\cref{sec:setup}) and turn it into ScoutNVS in three steps, each validated in \cref{tab:roadmap}.
We first replace its high-resolution KV cache with a low-resolution scout that keeps the whole context, and store the frames themselves as RGB (\cref{sec:explicit_memory}).
We then train the scout to generalize across context lengths (\cref{sec:long_streams}).
Finally, we add a high-resolution model that renders the target from only the regions of the stored frames selected by the scout's attention (\cref{sec:hr_on_demand}).
\Cref{fig:overview} shows the resulting model.

\subsection{Problem Setup and Baseline}
\label{sec:setup}

\begingroup
\setlength{\columnsep}{3mm}
\begin{wrapfigure}{r}{0.38\linewidth}
  \vspace{-4mm}
  \centering
  \includegraphics[width=\linewidth]{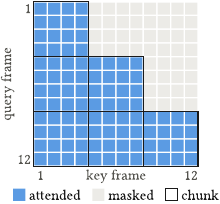}
  \vspace{-5mm}
  \caption{\textbf{Chunk-causal attention} with chunks of $C{=}4$.}
  \label{fig:chunk_causal}
  \vspace{-3mm}
\end{wrapfigure}
\paragraph{Online NVS.}
A moving camera observes a static scene as a stream of frames $I_t\in\mathbb{R}^{H\times W\times 3}$, $t=1,2,\dots$, with known per-frame camera poses $c_t$, each consisting of intrinsics $\mathbf{K}_t$ and a world-to-camera pose $\mathbf{T}_t\in SE(3)$.
At any time, an arbitrary target camera pose $c_q$ may arrive, and the model must render its view $\hat I_q$ from the frames observed so far.

\vspace{-3mm}
\paragraph{Baseline (\textsc{Config} A).} We start from the decoder-only LVSM~\cite{jin2025lvsm}
and adapt it to the streaming setting. It attends bidirectionally across the observed frames and re-encodes all of them for every query; we instead make its attention chunk-causal, 
so that the keys and values of earlier frames stay fixed and can be kept in a KV cache.
Frames and targets have resolution $512\times 512$, and each frame is split into $8{\times}8$ patches, giving $4{,}096$ tokens that carry the pixels and the Pl\"{u}cker rays~\cite{sitzmann2021light} of the frame's camera pose.
We encode frames in chunks of $C{=}4$: the tokens of a chunk attend to the cache and to each other, and their keys and values at every layer are then appended to the cache (\cref{fig:chunk_causal}).
Every frame is thus encoded with at least three other views, which slightly improves quality over frame-causal ($C=1$) attention (\cref{tab:roadmap}), but the system must buffer $C$ frames (0.1\,s at 30\,FPS) before encoding them.
A query is rendered by target tokens built from its camera pose, which attend to the cache and are never cached themselves; in training, targets rendered in parallel do not attend to each other.
Since every frame adds $4{,}096$ full-resolution tokens to the cache at each layer, the cache runs out of memory on an 80\,GB GPU beyond 128 frames (LVSM$^\dagger$ in \cref{fig:efficiency}).
\par\endgroup

\subsection{Dual-Resolution Memory of Every Frame}
\label{sec:explicit_memory}

The evidence for a target is often observed long before the query (\cref{fig:coverage}), so we must keep the whole stream in full detail.
The full-resolution KV cache of \textsc{Config} A is expensive and runs out of memory beyond 128 frames; a fixed-size state~\cite{zhang2026test,ma2026fast,Wang_2026_CVPR}  cannot return the exact pixels of a frame seen long ago~\cite{jelassi2024repeat,arora2024simple}.
We instead keep every frame in a dual-resolution memory: a low-resolution KV cache that covers the whole stream, and full-resolution RGB frames that keep its detail.

\vspace{-3mm}
\paragraph{Low-res scout (\textsc{Config} B).}
The \emph{scout} is the same transformer applied to frames downsampled to $64^2$, and it keeps a KV cache of every observed frame.
With the same $8{\times}8$ patches, a frame has 64 tokens instead of $4{,}096$, so the cache grows $64\times$ more slowly, and $1{,}024$ frames fit in about 9\,GB, including the cached RGB frames (\cref{fig:efficiency}).
The scout thus sees the whole context, and its attention later decides where the high-res model looks (\cref{sec:hr_on_demand}).

\vspace{-3mm}
\paragraph{Full-res cached RGB frames.}
From its KV cache alone, the scout renders the target at $64^2$, without fine detail.
To keep this detail, we store every frame and its camera pose losslessly, 
in 8-bit RGB at $3HW$ bytes per frame, far less than full-resolution keys and values.
The high-res model (\cref{sec:hr_on_demand}) reads the detail back from these frames.

\subsection{Generalizing Across Context Lengths}
\label{sec:long_streams}

The low resolution lets us train the scout on longer clips, but it does not generalize beyond them: from 64 to 256 observed frames, \textsc{Config} B loses 3.3\,dB, versus 0.5\,dB with the two fixes below (Tab.~\ref{tab:roadmap}).

\begin{figure}[t]
  \centering
  \includegraphics[width=\linewidth]{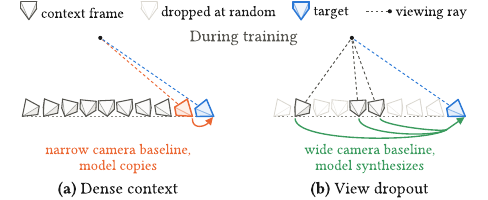}
     \caption{\textbf{View dropout during training.}
  (a) In a dense clip, a neighboring frame nearly matches the target, so the model learns to copy from input to target.
  (b) View dropout keeps a random subset of frames, effectively simulating a wider baseline, so the model must synthesize a novel view.}
  \label{fig:view_dropout}
  \vspace{-3mm}
\end{figure}

\vspace{-3mm}
\paragraph{View dropout (\textsc{Config} C).}
In a clip of consecutive frames, adjacent frames often closely resemble the target. As a result, the scout may learn to copy them instead of using the rest of the context (\cref{fig:view_dropout}a).
We therefore train on a random subset of $N$ context frames from each clip, with $N$ sampled log-uniformly from 2 to the number of context frames, and keep all of them with probability $0.2$.
Near-duplicate neighbors then become rare, so the scout must combine distant views (\cref{fig:view_dropout}b), and it sees varying context lengths and frame spacings.
View dropout improves the scout's rendering quality at 256 frames and with 4 sparse views (\cref{tab:roadmap}).

\begin{figure*}[t]
  \centering
  \includegraphics[width=\textwidth]{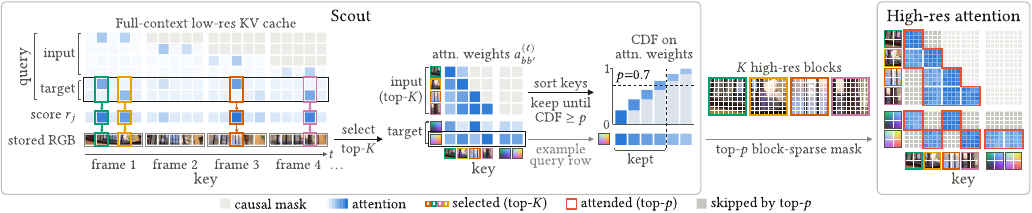}
    \caption{\textbf{Token selection and block-sparse attention.}
  Each token in the low-res KV cache is scored by the attention it receives from the target queries (\cref{eq:retrieval}), and the top-$K$ tokens are read from the cached RGB frames as $64{\times}64$-pixel regions ($8{\times}8$ high-res tokens).
  Each query block keeps the key blocks with the highest scout attention until their weights sum to $p$, and high-res layer $\ell$ attends only to these.
  }
  \label{fig:retrieval_sparse}
  \vspace{-3mm}
\end{figure*}

\vspace{-3mm}
\paragraph{Relative camera encoding (\textsc{Config} D).}
Pl\"{u}cker rays carry camera poses in a world frame fixed at the start of the stream, so on a long stream or with widely spaced views the scout sees poses unlike those in its training clips.
We replace them with PRoPE~\cite{li2026cameras}, which, as in GTA~\cite{miyato2024gta}, multiplies the query, key, and value of each token by a matrix built from the intrinsics and extrinsics of its frame.
Attention then depends on the cameras only through the relative projective transform between frames, which is invariant to the world frame, so the scout sees each frame only through its pose relative to the target.
PRoPE improves the scout further at every context length (\cref{tab:roadmap}).

\subsection{Rendering at High Resolution on Demand}
\label{sec:hr_on_demand}

\textsc{Config} D keeps the whole stream in its KV cache but renders at $64^2$.
The missing detail is in the cached RGB frames, but reading all of them at $512^2$ is what \textsc{Config} A could not afford.
A target, however, needs only a small part of the context.
When a public LVSM checkpoint renders from $1/8$ of the frames, the choice of frames changes PSNR by 8--11\,dB, and from 32 frames on, a well-chosen $1/8$ even beats all frames (\cref{fig:what_to_keep}).
We therefore let the scout decide where to look and read only those regions at full resolution.

\vspace{-3mm}
\paragraph{High-res model with token selection (\textsc{Config} E).}
To render a query, the scout runs its target tokens $\mathcal{Q}$ against the cache, as in \textsc{Config} B.
Its attention measures how much each cached token contributes to the target.
With $A^{(\ell,h)}_{ij}$ the scout's attention of token $i$ to token $j$ at layer $\ell$ and head $h$, we score
\begin{equation}
  r_j=\sum_{\ell=1}^{N_\ell}\sum_{h=1}^{N_h}\sum_{i\in\mathcal{Q}}A^{(\ell,h)}_{ij}
  \label{eq:retrieval}
\end{equation}
and keep the $K$ cached tokens with the highest $r_j$, once per query (\cref{fig:retrieval_sparse}).
During training, $K$ is sampled from $\{128, 256, \dots, 768\}$, which exposes the high-res model to varying amounts of evidence and helps it generalize; at inference, we use $K{=}256$.
Since both models use $8{\times}8$ patches, each scout token covers the same image region as an $8{\times}8$ block of high-resolution tokens.
We read these blocks from the cached RGB frames at full resolution, with the camera poses and pixel coordinates of their source frames.

The high-res model renders the target at $512^2$ from the $K$ selected blocks alone: its input is the $64 \cdot K$ selected tokens and the $4{,}096$ target tokens.
It shares the scout's architecture and is initialized from the scout's weights.
With $K$ fixed at inference, its cost does not grow with the stream.
With 1,024 observed frames, the selected tokens are only 0.4\% of all high-resolution tokens.
Even so, it outperforms \textsc{Config} A, which reads every token at $512^2$ (\cref{tab:roadmap}).

\input{table/main_online_infer}

\vspace{-3mm}
\paragraph{Block-sparse attention (\textsc{Config} F).}
In the high-res model, dense attention over the $64 \cdot K + 4{,}096$ tokens now dominates the cost.
We make it block-sparse~\cite{jiang2024minference,yuan2025native,lu2026moba}: we group the high-res tokens into blocks of $8{\times}8$, each corresponding to one scout token, and let each query block attend to only a few key blocks, chosen by the scout.
More specifically, at layer $\ell$ and head $h$, we score a query block $b$ and a key block $b'$ by the scout's full-context attention $A^{(\ell,h)}_{bb'}$ between their scout tokens; since the scout caches queries as well as keys and values, this takes one dot product per pair.
We renormalize these scores over $\mathcal{V}(b)$, the target and the selected top-K blocks that $b$ can attend to,
\begin{equation}
  a^{(\ell,h)}_{bb'}=\frac{A^{(\ell,h)}_{bb'}}{\sum_{b''\in\mathcal{V}(b)}A^{(\ell,h)}_{bb''}},
  \qquad b'\in\mathcal{V}(b),
  \label{eq:renorm}
\end{equation}
and let $b$ attend only to $\mathcal{N}^{(\ell,h)}_p(b)$, the fewest key blocks whose scores sum to at least $p{=}0.7$, as in nucleus sampling~\cite{holtzman2019curious} and top-$p$ sparse attention~\cite{lin2026twilight} (\cref{fig:retrieval_sparse}).
Rendering is then $2.4\times$ faster than in \textsc{Config} E (\cref{tab:roadmap}).

\subsection{Training and Final Model}
\label{sec:training}

\paragraph{Training.}
We train in two stages.
Stage~1 trains the scout with view dropout to render held-out frames of each clip from the others.
Stage~2 freezes the scout and trains the high-res model with one target per clip, since tokens are selected for one target at a time.
Both stages minimize
\begin{equation}
  \mathcal{L}=\big\lVert\hat I-I\big\rVert_2^2+\lambda\,\mathcal{L}_{\text{VGG}}(\hat I,I),
  \label{eq:loss}
\end{equation}
where $\mathcal{L}_{\text{VGG}}$ is a perceptual loss~\cite{johnson2016perceptual} on VGG-19 features~\cite{simonyan2014very} and $\lambda$ balances the two terms.

\vspace{-3mm}
\paragraph{Final model.}
At inference, ScoutNVS encodes each arriving chunk with the scout, appends the resulting low-res queries, keys, and values to the KV cache, and stores the full-res RGB frames and camera poses (\cref{fig:overview}).
For each query, the high-res model renders the target from the $K$ blocks the scout selects, with top-$p$ block-sparse attention.
Only the scout's attention over the cache grows with the stream.

%% file: table/main_online_infer.tex
\definecolor{groupbg}{HTML}{F5F5F5}  %

\providecommand{\first}{}\providecommand{\second}{}
\renewcommand{\first}[1]{\textbf{#1}}
\renewcommand{\second}[1]{\underline{#1}}
\providecommand{\cmark}{\textcolor{green!60!black}{\ding{51}}}
\providecommand{\xmark}{\textcolor{red!80!black}{\ding{55}}}
\providecommand{\oom}{\textcolor{gray}{OOM}}

\begin{table*}[t]
\centering
\vspace{-2mm}
\caption{\textbf{Long-context NVS: rendering next frame.}
Frame $N$ is rendered from the first $N{-}1$ frames, observed in order.
$^\dagger$: offline method adapted to the online setting with chunk-causal attention.
The w/ variants attend only to the 8 most recent frames (sliding window) or the 8 frames with the most frustum overlap (pose overlap).
Latency: time to observe one frame and render one target at 256 ScanNet++ frames.
\oom{}: out of memory on one 80\,GB GPU.
\textbf{Bold}: best, \underline{underlined}: second best.}
\label{tab:long_nvs_last}
\setlength{\tabcolsep}{2.5pt}
\setlength{\aboverulesep}{0pt}
\setlength{\belowrulesep}{0pt}
\renewcommand{\arraystretch}{1.2}
\resizebox{\textwidth}{!}{%
\begin{tabular}{l !{\vrule width 0.8pt} ccc ccc !{\vrule width 0.8pt} ccc ccc !{\vrule width 0.8pt} ccc ccc ccc !{\vrule width 0.8pt} c}
\toprule
\multirow{3}{*}{Method} & \multicolumn{6}{c!{\vrule width 0.8pt}}{\textbf{RealEstate10K}} &
\multicolumn{6}{c!{\vrule width 0.8pt}}{\textbf{DL3DV}} &
\multicolumn{9}{c!{\vrule width 0.8pt}}{\textbf{ScanNet++}} & \textbf{Latency} \\
\cmidrule(lr){2-7} \cmidrule(lr){8-13} \cmidrule(lr){14-22} \cmidrule(lr){23-23}
& \multicolumn{3}{c}{64 frames} & \multicolumn{3}{c!{\vrule width 0.8pt}}{128 frames} &
\multicolumn{3}{c}{64 frames} & \multicolumn{3}{c!{\vrule width 0.8pt}}{128 frames} &
\multicolumn{3}{c}{256 frames} & \multicolumn{3}{c}{512 frames} & \multicolumn{3}{c!{\vrule width 0.8pt}}{1024 frames} & 256 frames \\
\cmidrule(lr){2-4} \cmidrule(lr){5-7} \cmidrule(lr){8-10} \cmidrule(lr){11-13} \cmidrule(lr){14-16} \cmidrule(lr){17-19} \cmidrule(lr){20-22} \cmidrule(lr){23-23}
& PSNR$\uparrow$ & SSIM$\uparrow$ & LPIPS$\downarrow$ & PSNR$\uparrow$ & SSIM$\uparrow$ & LPIPS$\downarrow$ & PSNR$\uparrow$ & SSIM$\uparrow$ & LPIPS$\downarrow$ & PSNR$\uparrow$ & SSIM$\uparrow$ & LPIPS$\downarrow$ & PSNR$\uparrow$ & SSIM$\uparrow$ & LPIPS$\downarrow$ & PSNR$\uparrow$ & SSIM$\uparrow$ & LPIPS$\downarrow$ & PSNR$\uparrow$ & SSIM$\uparrow$ & LPIPS$\downarrow$ & ms$\downarrow$ \\
\midrule
LVSM$^\dagger$
  & \second{33.29} & 0.949 & 0.076 & 28.77 & 0.876 & 0.159 & \second{22.88} & 0.731 & 0.244 & 24.23 & 0.763 & 0.216 & \oom{} & \oom{} & \oom{} & \oom{} & \oom{} & \oom{} & \oom{} & \oom{} & \oom{} & \oom{} \\
\quad w/ sliding window
  & \second{33.29} & \second{0.952} & 0.068 & \second{33.57} & \second{0.951} & \second{0.075} & 21.80 & 0.698 & 0.266 & \second{25.51} & \second{0.813} & \second{0.177} & 20.47 & \second{0.832} & \second{0.256} & \second{20.79} & \second{0.840} & \second{0.253} & \second{22.45} & \second{0.839} & \second{0.250} & 209.1 \\
\quad w/ pose overlap
  & 32.82 & 0.941 & 0.081 & 33.07 & 0.939 & 0.092 & 21.87 & 0.699 & 0.275 & 24.82 & 0.787 & 0.211 & \second{20.50} & 0.830 & 0.265 & 19.89 & 0.810 & 0.314 & 16.48 & 0.744 & 0.449 & 209.1 \\
Efficient-LVSM$^\dagger$
  & 30.97 & 0.927 & 0.073 & 29.36 & 0.899 & 0.095 & 20.61 & 0.615 & 0.306 & 21.51 & 0.652 & 0.260 & 18.52 & 0.752 & 0.307 & \oom{} & \oom{} & \oom{} & \oom{} & \oom{} & \oom{} & 330.6 \\
\quad w/ sliding window
  & 28.90 & 0.897 & 0.096 & 29.19 & 0.897 & 0.102 & 17.35 & 0.491 & 0.477 & 20.61 & 0.622 & 0.291 & 18.23 & 0.743 & 0.318 & 18.19 & 0.736 & 0.331 & 21.17 & 0.766 & 0.271 & 151.0 \\
\quad w/ pose overlap
  & 28.64 & 0.889 & 0.111 & 29.04 & 0.892 & 0.116 & 18.70 & 0.542 & 0.399 & 21.09 & 0.649 & 0.289 & 17.53 & 0.731 & 0.354 & 17.49 & 0.733 & 0.378 & 14.70 & 0.689 & 0.498 & 151.0 \\
LaCT$^\dagger$
  & 30.74 & 0.916 & 0.073 & 23.58 & 0.770 & 0.196 & 20.40 & 0.614 & 0.244 & 18.82 & 0.524 & 0.351 & 14.85 & 0.658 & 0.527 & 13.31 & 0.606 & 0.598 & 13.41 & 0.616 & 0.623 & 44.3 \\
FSM
  & 33.02 & 0.948 & \second{0.059} & 18.63 & 0.557 & 0.592 & 22.37 & 0.716 & \first{0.190} & 18.04 & 0.473 & 0.539 & 14.36 & 0.413 & 0.718 & 12.52 & 0.358 & 0.751 & 11.65 & 0.317 & 0.758 & 47.7 \\
Token memory
  & 29.40 & 0.886 & 0.078 & 29.11 & 0.880 & 0.089 & 18.47 & 0.500 & 0.302 & 19.14 & 0.527 & 0.273 & 17.12 & 0.663 & 0.331 & 17.41 & 0.662 & 0.340 & 19.09 & 0.682 & 0.333 & \second{39.3} \\
tttLRM
  & 26.73 & 0.884 & 0.138 & 21.74 & 0.797 & 0.248 & 22.46 & \second{0.748} & 0.238 & 20.43 & 0.710 & 0.297 & 16.56 & 0.701 & 0.473 & \oom{} & \oom{} & \oom{} & \oom{} & \oom{} & \oom{} & 176.6 \\
\textbf{ScoutNVS (Ours)}
  & \first{36.36} & \first{0.973} & \first{0.054} & \first{35.21} & \first{0.966} & \first{0.067} & \first{23.86} & \first{0.774} & \second{0.222} & \first{26.90} & \first{0.846} & \first{0.159} & \first{23.72} & \first{0.878} & \first{0.200} & \first{23.71} & \first{0.873} & \first{0.219} & \first{25.08} & \first{0.859} & \first{0.216} & \first{35.0} \\
\bottomrule
\end{tabular}%
}
  \vspace{-3mm}
\end{table*}

\begin{table}[t]
\centering
\caption{\textbf{Long-context NVS: rendering held-out frames.}
Eight evenly spaced frames of each $N$-frame ScanNet++ sequence are held out and rendered from the other $N{-}8$.
Offline methods attend to all of these frames jointly, or only to the 8 with the most frustum overlap (w/ pose overlap); online methods observe them in order.}
\label{tab:long_nvs_middle}
\setlength{\tabcolsep}{2.5pt}
\setlength{\aboverulesep}{0pt}
\setlength{\belowrulesep}{0pt}
\renewcommand{\arraystretch}{1.2}
\resizebox{\linewidth}{!}{%
\begin{tabular}{@{}c@{\hspace{4pt}}l ccc ccc ccc}
\toprule
& \multirow{2}{*}{Method} & \multicolumn{3}{c}{256 frames} & \multicolumn{3}{c}{512 frames} & \multicolumn{3}{c}{1024 frames} \\
\cmidrule(lr){3-5} \cmidrule(lr){6-8} \cmidrule(lr){9-11}
& & PSNR$\uparrow$ & SSIM$\uparrow$ & LPIPS$\downarrow$ & PSNR$\uparrow$ & SSIM$\uparrow$ & LPIPS$\downarrow$ & PSNR$\uparrow$ & SSIM$\uparrow$ & LPIPS$\downarrow$ \\
\midrule
\multirow{5}{*}{\rotatebox[origin=c]{90}{Offline}}
& LVSM
  & \second{23.10} & \second{0.916} & 0.187 & \second{22.56} & \second{0.886} & \second{0.224} & \oom{} & \oom{} & \oom{} \\
& \quad w/ pose overlap
  & 22.48 & 0.900 & 0.204 & 21.82 & 0.875 & 0.232 & \second{21.06} & \second{0.855} & \second{0.276} \\
& LagerNVS
  & 19.11 & 0.744 & 0.331 & 17.64 & 0.698 & 0.398 & \oom{} & \oom{} & \oom{} \\
& \quad w/ pose overlap
  & 20.29 & 0.790 & 0.290 & 19.58 & 0.764 & 0.322 & 18.73 & 0.744 & 0.371 \\
& LaCT
  & 22.45 & 0.883 & \second{0.174} & \oom{} & \oom{} & \oom{} & \oom{} & \oom{} & \oom{} \\
\midrule
\multirow{5}{*}{\rotatebox[origin=c]{90}{Online}}
& LaCT$^\dagger$
  & 15.11 & 0.672 & 0.523 & 13.27 & 0.617 & 0.587 & 12.55 & 0.616 & 0.621 \\
& FSM
  & 13.83 & 0.451 & 0.727 & 12.13 & 0.359 & 0.768 & 11.05 & 0.261 & 0.785 \\
& Token memory
  & 12.26 & 0.598 & 0.547 & 12.05 & 0.586 & 0.556 & 12.38 & 0.600 & 0.552 \\
& tttLRM
  & 18.53 & 0.784 & 0.380 & \oom{} & \oom{} & \oom{} & \oom{} & \oom{} & \oom{} \\
& \textbf{ScoutNVS (Ours)}
  & \first{26.35} & \first{0.924} & \first{0.162} & \first{25.90} & \first{0.906} & \first{0.176} & \first{24.71} & \first{0.880} & \first{0.218} \\
\bottomrule
\end{tabular}%
}
  \vspace{-3mm}
\end{table}

%% file: sec/5_results.tex
\section{Experimental Results}
\label{sec:experiments}

\definecolor{groupbg}{HTML}{F5F5F5}  %

\providecommand{\cmark}{\textcolor{green!60!black}{\ding{51}}}
\providecommand{\xmark}{\textcolor{red!80!black}{\ding{55}}}
\providecommand{\oom}{\textcolor{gray}{OOM}}

\subsection{Experimental Setup}
\label{sec:exp_setup}

\paragraph{Datasets.}
Unless noted otherwise, all methods are trained at $512^2$ on SpatialVID~\cite{wang2026spatialvid}, DL3DV~\cite{ling2024dl3dv}, and RealEstate10K~\cite{zhou2018stereo} in a 65:30:5 ratio favoring larger and harder datasets, with SpatialVID poses from VGGT-$\Omega$~\cite{wang2026vggt}.
We evaluate on held-out scenes of RealEstate10K and DL3DV and on ScanNet++~\cite{yeshwanth2023scannet++}, which is used only for evaluation.
Each test sequence is the first $N$ frames of a scene, taken at 6\,fps on ScanNet++ and evenly subsampled to 128 frames on RealEstate10K and DL3DV, so a larger $N$ extends the trajectory.

\vspace{-3mm}
\paragraph{Baselines.}
We compare with three offline transformers, LVSM~\cite{jin2025lvsm}, LagerNVS~\cite{szymanowicz2026lagernvs}, and LaCT~\cite{zhang2026test}, which process all views jointly.
Among online methods, LVSM$^\dagger$ (\textsc{Config} A) and Efficient-LVSM$^\dagger$~\cite{jia2026efficient} keep a full-resolution KV cache, LaCT$^\dagger$, FSM~\cite{ma2026fast}, and Token memory keep a fixed-size memory, and tttLRM~\cite{Wang_2026_CVPR} updates 3D Gaussians as frames arrive.
Token memory adapts the recurrent token state of CUT3R~\cite{wang2025continuous} to posed NVS, following NSTM~\cite{elmieh2026online}.
$^\dagger$ marks offline methods that we adapt to the online setting.
All baselines except tttLRM are retrained on our data and run with FlashAttention~\cite{dao2022flashattention}; their training details are in the supplementary.
For tttLRM, we use the official checkpoint, which outperforms our retrained model, at its native resolution of $540{\times}960$, and crop its renderings to $512^2$.
For every other baseline with a public checkpoint, our retrained model outperforms the official one in our long-context setting.

\begin{figure*}[t]
  \centering
  \includegraphics[width=\textwidth]{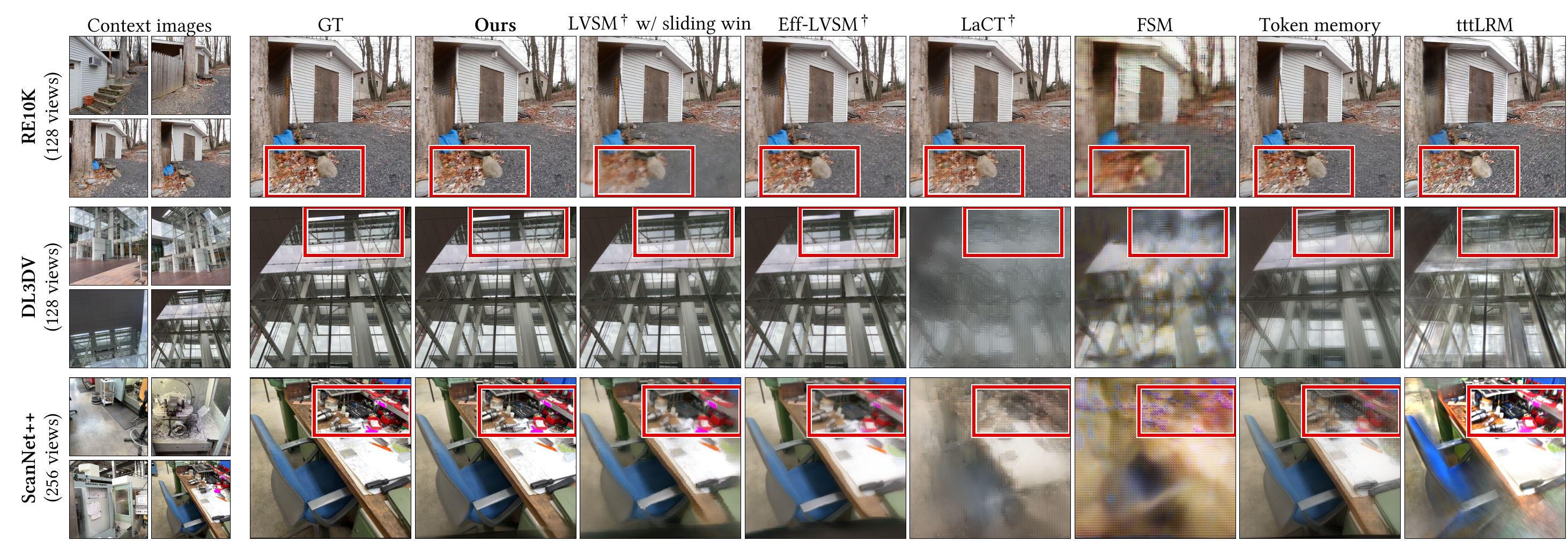}
\caption{\textbf{Qualitative comparison (next frame).}
Frame $N$ is rendered from the first $N{-}1$ frames on RealEstate10K, DL3DV, and ScanNet++ ($N{=}128$, $128$, $256$ from top); the left columns show four of the observed frames.
ScoutNVS keeps fine details (red boxes) that other methods blur or lose.}
  \label{fig:qualitative}
  \vspace{-4mm}
\end{figure*}

\vspace{-3mm}
\paragraph{Implementation details.}
On 65-frame training clips, the scout is trained at $64^2$ for 100k steps with batch size 512 to render 8 frames from the other 57.
The high-res model is trained at $512^2$ for 200k steps with batch size 128 to render one frame from the other 64, with $K$ sampled from $\{128, 256, \dots, 768\}$.
Both use AdamW~\cite{loshchilov2017fixing} ($\beta_1{=}0.9$, $\beta_2{=}0.95$, weight decay $0.05$, gradient clipping $1.0$) with a cosine schedule peaking at $4{\times}10^{-4}$ and $2{\times}10^{-4}$ after 3k and 2k warmup steps, respectively, $\lambda{=}0.0625$, and 64 H100 GPUs.
At inference, $K{=}256$ and $p{=}0.7$.
As in the baselines, dense attention uses FlashAttention~\cite{dao2022flashattention}, and attention to a KV cache uses Flash-Decoding~\cite{dao2023flashdecoding}.
All speed and memory measurements use a single 80\,GB H100.

\subsection{Comparison with State-of-the-Art Methods}
\label{sec:exp_long}
\begin{figure}[t]
  \centering
  \includegraphics[width=\linewidth]{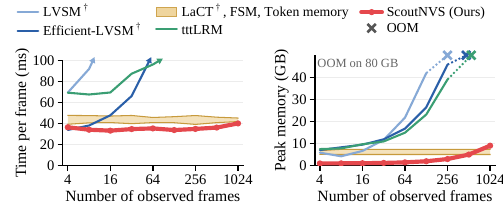}
  \vspace{-5mm}
  \caption{\textbf{Efficiency.}
  Rendering speed and peak GPU memory over the number of observed frames.
  }
  \label{fig:efficiency}
  \vspace{-2mm}
\end{figure}

We compare ScoutNVS with online methods on rendering the next frame, as in streaming use (\cref{tab:long_nvs_last}), and with offline and online methods on rendering held-out frames inside a sequence (\cref{tab:long_nvs_middle}).
We then check that its long-context design does not hurt with few views (\cref{tab:sparse_view}), show qualitative results (\cref{fig:qualitative}), measure its speed and memory (\cref{fig:efficiency}), and test how well it uses a growing context (\cref{tab:frame_spacing_scannetpp}) and whether it still uses frames observed long ago (\cref{tab:first_chunk_recall}).

\input{table/main_stride}

\vspace{-3mm}
\paragraph{Rendering the next frame.}
We observe the first $N{-}1$ frames of a sequence in order and render frame $N$ (\cref{tab:long_nvs_last}).
ScoutNVS performs best at every context length on all three datasets, by 1.0 to 3.2\,dB in PSNR over the strongest baseline and by at least 2.6\,dB on ScanNet++, where the contexts are longest.
Methods with a full-resolution KV cache run out of memory at 256 (LVSM$^\dagger$) and 512 frames (Efficient-LVSM$^\dagger$), and methods with a fixed-size memory fall far behind, which is the trade-off between a detailed but expensive and a cheap but lossy context.
Attending only to the most recent frames or to the frames with the most pose overlap avoids running out of memory, but LVSM$^\dagger$ then trails ScoutNVS by 2.6 and 8.6\,dB at 1024 frames.
Even where it fits in memory, the full context does not help LVSM$^\dagger$: at 128 frames, it falls behind its sliding-window variant on RealEstate10K and DL3DV.

\input{table/main_recall}

\vspace{-3mm}
\paragraph{Rendering held-out frames.}
We hold out $8$ evenly spaced interior frames and render them after all remaining frames are observed (\cref{tab:long_nvs_middle}).
Offline methods encode their context jointly for each target, whereas ScoutNVS encodes each frame once, in order, as it arrives.
Even so, ScoutNVS outperforms every offline method by more than 3\,dB in PSNR at every length, and LVSM and LagerNVS run out of memory at 1024 frames.
Since most targets are far from the end of the stream, online methods must recall frames observed long ago; those with a fixed-size memory fall far behind, and tttLRM runs out of memory beyond 256 frames.

\vspace{-3mm}
\paragraph{Fixed target, growing context.}
In \cref{tab:long_nvs_last,tab:long_nvs_middle}, a longer context also extends the observed trajectory, so it covers more of the scene.
To isolate how well each method uses additional frames, we always render the 128th frame of each ScanNet++ sequence and keep the trajectory before it fixed (\cref{tab:frame_spacing_scannetpp}).
Sampling this trajectory with stride 8, 2, or 1 grows the context from 15 to 127 frames.
Most of the methods improve with more frames, but ScoutNVS gains the most, so its lead widens as the context grows.

\vspace{-3mm}
\paragraph{Long-range recall.}
\label{sec:exp_recall}
To test whether ScoutNVS still uses frames observed long ago, we observe $N$ frames of a ScanNet++ sequence in order and then render its first frame, which is excluded from the context (\cref{tab:first_chunk_recall}).
Its content appears mainly in the frames observed first, so the model must keep them usable while $N$ grows.
ScoutNVS reads them back from the cached RGB frames and loses only 0.7\,dB from $N{=}16$ to $256$.
LaCT$^\dagger$ and FSM forget them as $N$ grows, Token memory and tttLRM stay far behind at every $N$, and LVSM$^\dagger$ runs out of memory at $N{=}256$.
With a sliding window, LVSM$^\dagger$ evicts these frames and falls far behind at every $N$, while with pose overlap it stays nearly flat but still trails ScoutNVS by more than 6\,dB.

\input{table/main_sparse_view}

\vspace{-3mm}
\paragraph{Sparse input views.}
\label{sec:exp_sparse}
Since ScoutNVS is built for long contexts, we also test it on standard sparse-view NVS, against offline methods that process all views jointly and are trained on the same data (\cref{tab:sparse_view}).
With so few views, it reads the whole context at full resolution.
It performs best on all three metrics, ahead of the strongest of these methods by 4.4 and 0.8\,dB in PSNR on RealEstate10K and DL3DV, so its long-context design does not hurt with few views.

\vspace{-3mm}
\paragraph{Qualitative results.}
\Cref{fig:qualitative} compares the methods under the next-frame protocol, at 128 frames on RealEstate10K and DL3DV and at 256 on ScanNet++.
Other methods blur or lose the fine details in the boxed regions, while ScoutNVS keeps them.

\vspace{-3mm}
\paragraph{Efficiency.}
\Cref{fig:efficiency} shows latency and peak memory as the context grows.
ScoutNVS stays at 25 to 30\,FPS up to 1024 frames with 9.1\,GB, since its high-res model always reads $K$ blocks.
Full-resolution KV caches run out of memory beyond 128 frames (LVSM$^\dagger$) and 256 frames (Efficient-LVSM$^\dagger$), and methods with a fixed-size memory are slower than ScoutNVS at every context length.

\begin{figure}[t]
  \centering
  \includegraphics[width=\linewidth]{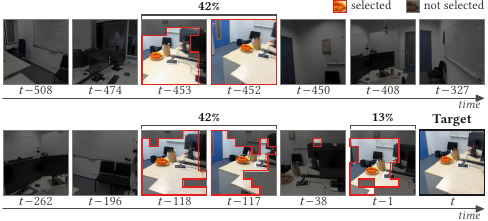}
  \vspace{-5mm}
  \caption{\textbf{Retrieved evidence.}
  ScoutNVS reads the frames that saw the target's desk, even 453 frames earlier, and skips other views, including a similar desk.}
  \label{fig:selection}
  \vspace{-3mm}
\end{figure}

\subsection{Analysis}
\label{sec:exp_analysis}

\paragraph{Retrieved evidence.}
\Cref{fig:selection} shows which context frames the scout reads for one target.
Most of the read tokens come from frames that saw the same desk 116 to 119 and 452 to 453 frames earlier, while other views, including another desk with monitors, are not read.

\vspace{-3mm}
\paragraph{Ablation study.}
\label{sec:exp_ablation}
We ablate ScoutNVS on DL3DV with 128 frames under the next-frame protocol, keeping the high-res model and $K{=}256$ fixed unless varied.
\Cref{tab:abl_main_dl3dv128}a compares selection strategies: the scout's attention works best and the most recent frames come second, but unlike recency, attention reaches frames observed long before the target (\cref{fig:selection}).
In the long-range recall setting, attention leads recency by 16\,dB at $N{=}256$ (see supplementary).
\Cref{tab:abl_main_dl3dv128}b shows that raising the budget beyond $K{=}256$ barely changes quality but adds memory and latency.
\Cref{tab:abl_main_dl3dv128}c shows that single scout tokens, each covering an $8{\times}8$ block of high-res tokens, beat larger blocks and whole frames, since with the same budget they can draw on more frames.

\Cref{tab:abl_main_dl3dv128}d varies the scout resolution, with a scout fine-tuned at each resolution under the same short schedule, so the $64^2$ row differs slightly from the default.
A $32^2$ scout loses 0.9\,dB, while a $128^2$ scout gains only 0.35\,dB at more than $4\times$ the memory and latency.
\Cref{tab:abl_main_dl3dv128}e shows that applying the block-sparse mask only at inference to the dense model (\textsc{Config} E) costs 2.5 to 4.0\,dB, whereas training with it matches dense attention at $2.4\times$ the speed. 
Training with a sparser mask also makes the model robust to sparser inference: from $p{=}0.9$ to $p{=}0.5$ at inference, the model trained with $p{=}0.5$ loses only 0.02\,dB, whereas the one trained with $p{=}0.9$ loses 1.1\,dB.

\input{table/main_ablation}

%% file: table/main_stride.tex
\providecommand{\first}[1]{\textbf{#1}}
\providecommand{\second}[1]{\underline{#1}}

\begin{table}[t]
\centering
\caption{\textbf{Long-context NVS: fixed target, growing context.}
The 128th frame of each ScanNet++ sequence is rendered from the frames before it, sampled with stride 8, 2, or 1 (15, 63, or 127 frames) and observed in order.
ScoutNVS gains the most as the context grows.}
\label{tab:frame_spacing_scannetpp}
\setlength{\tabcolsep}{2.5pt}
\setlength{\aboverulesep}{0pt}
\setlength{\belowrulesep}{0pt}
\renewcommand{\arraystretch}{1.2}
\resizebox{\columnwidth}{!}{%
\begin{tabular}{l ccc ccc ccc}
\toprule
\multirow{2}{*}{Method} & \multicolumn{3}{c}{Stride ${\times}8$} & \multicolumn{3}{c}{Stride ${\times}2$} & \multicolumn{3}{c}{Stride ${\times}1$} \\
\cmidrule(lr){2-4} \cmidrule(lr){5-7} \cmidrule(lr){8-10}
& PSNR$\uparrow$ & SSIM$\uparrow$ & LPIPS$\downarrow$ & PSNR$\uparrow$ & SSIM$\uparrow$ & LPIPS$\downarrow$ & PSNR$\uparrow$ & SSIM$\uparrow$ & LPIPS$\downarrow$ \\
\midrule
LVSM$^\dagger$
  & \second{16.66} & \second{0.734} & 0.464 & \second{19.38} & 0.807 & 0.323 & \second{21.02} & \second{0.847} & \second{0.271} \\
\quad w/ sliding window
  & 15.58 & 0.716 & 0.493 & 17.75 & 0.768 & 0.374 & 19.70 & 0.830 & 0.275 \\
\quad w/ pose overlap
  & 16.34 & 0.728 & 0.474 & 18.12 & 0.774 & 0.377 & 18.83 & 0.799 & 0.337 \\
LaCT$^\dagger$
  & 14.87 & 0.666 & 0.455 & 17.56 & 0.730 & 0.328 & 17.58 & 0.723 & 0.398 \\
FSM
  & 15.62 & 0.698 & \first{0.421} & 18.00 & 0.757 & \second{0.295} & 16.87 & 0.668 & 0.546 \\
Token memory
  & 13.57 & 0.642 & 0.496 & 15.47 & 0.656 & 0.419 & 17.56 & 0.688 & 0.328 \\
tttLRM
  & 15.32 & 0.734 & \second{0.430} & 18.61 & \second{0.811} & 0.314 & 18.80 & 0.811 & 0.324 \\
\textbf{ScoutNVS (Ours)}
  & \first{17.10} & \first{0.745} & 0.441 & \first{20.67} & \first{0.832} & \first{0.289} & \first{23.35} & \first{0.886} & \first{0.211} \\
\bottomrule
\end{tabular}%
}
  \vspace{-3mm}
\end{table}

%% file: table/main_recall.tex
\providecommand{\first}[1]{\textbf{#1}}
\providecommand{\second}[1]{\underline{#1}}
\providecommand{\oom}{\textcolor{gray}{OOM}}

\begin{table}[t]
\centering
\caption{\textbf{Long-range recall.}
After observing $N$ frames of a ScanNet++ sequence in order, its first frame, which is excluded from the context, is rendered.
ScoutNVS barely forgets its first frame.}
\label{tab:first_chunk_recall}
\setlength{\tabcolsep}{3pt}
\setlength{\aboverulesep}{0pt}
\setlength{\belowrulesep}{0pt}
\renewcommand{\arraystretch}{1.2}
\resizebox{\linewidth}{!}{%
\begin{tabular}{l ccc ccc ccc}
\toprule
\multirow{2}{*}{Method} & \multicolumn{3}{c}{$N{=}16$} & \multicolumn{3}{c}{$N{=}64$} & \multicolumn{3}{c}{$N{=}256$} \\
\cmidrule(lr){2-4} \cmidrule(lr){5-7} \cmidrule(lr){8-10}
& PSNR$\uparrow$ & SSIM$\uparrow$ & LPIPS$\downarrow$ & PSNR$\uparrow$ & SSIM$\uparrow$ & LPIPS$\downarrow$ & PSNR$\uparrow$ & SSIM$\uparrow$ & LPIPS$\downarrow$ \\
\midrule
LVSM$^\dagger$
  & \second{25.35} & \second{0.897} & \second{0.159} & 20.19 & 0.760 & 0.356 & \oom{} & \oom{} & \oom{} \\
\quad w/ sliding window
  & 17.42 & 0.706 & 0.438 & 13.58 & 0.625 & 0.617 & 12.76 & 0.616 & 0.641 \\
\quad w/ pose overlap
  & 24.71 & 0.874 & 0.178 & \second{24.72} & 0.880 & \second{0.174} & \second{23.90} & \second{0.879} & \second{0.177} \\
LaCT$^\dagger$
  & 21.12 & 0.763 & 0.210 & 17.08 & 0.658 & 0.416 & 15.02 & 0.622 & 0.561 \\
FSM
  & 22.40 & 0.817 & 0.171 & 17.73 & 0.671 & 0.393 & 13.04 & 0.399 & 0.735 \\
Token memory
  & 13.87 & 0.569 & 0.501 & 12.64 & 0.559 & 0.553 & 12.34 & 0.563 & 0.560 \\
tttLRM
  & 17.27 & 0.875 & 0.211 & 20.55 & \second{0.885} & 0.206 & 19.31 & 0.800 & 0.322 \\
\textbf{ScoutNVS (Ours)}
  & \first{30.92} & \first{0.935} & \first{0.124} & \first{30.76} & \first{0.936} & \first{0.123} & \first{30.18} & \first{0.935} & \first{0.126} \\

\bottomrule
\end{tabular}%
}
\vspace{-3mm}
\end{table}

%% file: table/main_sparse_view.tex
\providecommand{\first}[1]{\textbf{#1}}
\providecommand{\second}[1]{\underline{#1}}
\providecommand{\oom}{\textcolor{gray}{OOM}}

\begin{table}[t]
\centering
\caption{\textbf{Sparse-view NVS.}
RealEstate10K with $2$ context views (pixelSplat split) and DL3DV with $4$, on their official target views.
Despite being trained for long-context view synthesis, ScoutNVS outperforms all baselines, which are trained on the same data.
}
\label{tab:sparse_view}
\setlength{\tabcolsep}{3pt}
\setlength{\aboverulesep}{0pt}
\setlength{\belowrulesep}{0pt}
\renewcommand{\arraystretch}{1.2}
\resizebox{\linewidth}{!}{%
\begin{tabular}{l ccc ccc}
\toprule
\multirow{2}{*}{Method} & \multicolumn{3}{c}{\textbf{RealEstate10K} (2 views)} &
\multicolumn{3}{c}{\textbf{DL3DV} (4 views)} \\
\cmidrule(lr){2-4} \cmidrule(lr){5-7}
& PSNR$\uparrow$ & SSIM$\uparrow$ & LPIPS$\downarrow$ & PSNR$\uparrow$ & SSIM$\uparrow$ & LPIPS$\downarrow$ \\
\midrule
LVSM
  & \second{23.08} & \second{0.775} & \second{0.264} & \second{22.25} & \second{0.700} & \second{0.286} \\
LagerNVS
  & 20.55 & 0.686 & 0.313 & 19.87 & 0.575 & 0.343 \\
LaCT
  & 19.75 & 0.669 & 0.300 & 17.90 & 0.521 & 0.326 \\
\textbf{ScoutNVS (Ours)}
  & \first{27.52} & \first{0.867} & \first{0.162} & \first{23.03} & \first{0.721} & \first{0.270} \\
\bottomrule
\end{tabular}%
}
  \vspace{-3mm}
\end{table}

%% file: table/main_ablation.tex
\providecommand{\first}[1]{\textbf{#1}}
\providecommand{\second}[1]{\underline{#1}}
\ifdefined\abllabA\else\newlength{\abllabA}\newlength{\abllabB}\fi

\begin{table}[t]
\centering
  \vspace{-2mm}
\caption{\textbf{Ablation study.}
DL3DV, next-frame protocol, 128 observed frames.
All variants render the target at $512^2$.
Memory (GB) and latency (ms) to render one target.
(ours): default setting.}
\label{tab:abl_main_dl3dv128}
\setlength{\tabcolsep}{2.5pt}
\setlength{\aboverulesep}{0pt}
\setlength{\belowrulesep}{0pt}
\renewcommand{\arraystretch}{1.2}
\settowidth{\abllabA}{\textbf{Attention (ours)}}
\settowidth{\dimen0}{\textbf{1 token (ours)}}\ifdim\dimen0>\abllabA\setlength{\abllabA}{\dimen0}\fi
\settowidth{\abllabB}{{\boldmath$64^2$}\textbf{ (64) (ours)}}
\settowidth{\dimen0}{{\boldmath$K{=}256$}\textbf{ (ours)}}\ifdim\dimen0>\abllabB\setlength{\abllabB}{\dimen0}\fi
\resizebox{\linewidth}{!}{%
\begin{tabular}{@{}c@{}}
\begin{tabular}[t]{p{\abllabA} ccc}
\multicolumn{4}{c}{\textbf{(a)} Selection strategy} \\
\toprule
& PSNR$\uparrow$ & SSIM$\uparrow$ & LPIPS$\downarrow$ \\
\midrule
Random                    & 18.15 & 0.505 & 0.543 \\
Recent                    & \second{26.57} & \second{0.840} & \second{0.166} \\
Uniform                   & 25.12 & 0.786 & 0.206 \\
Frustum overlap           & 26.03 & 0.816 & 0.195 \\
\textbf{Attention (ours)} & \first{26.90} & \first{0.846} & \first{0.159} \\
\bottomrule
\end{tabular}\hspace{1.2em}%
\begin{tabular}[t]{p{\abllabB} ccccc}
\multicolumn{6}{c}{\textbf{(b)} Selection budget} \\
\toprule
& PSNR$\uparrow$ & SSIM$\uparrow$ & LPIPS$\downarrow$ & Mem.$\downarrow$ & Latency$\downarrow$ \\
\midrule
$K{=}128$                            & 26.43 & 0.836 & 0.166 & 1.90 & 20.5 \\
{\boldmath$K{=}256$}\textbf{ (ours)} & \second{26.90} & \first{0.846} & \first{0.159} & 2.04 & 33.3 \\
$K{=}512$                            & \first{26.94} & \second{0.845} & \second{0.160} & 2.72 & 66.1 \\
$K{=}640$                            & 26.87 & 0.844 & 0.162 & 3.22 & 84.4 \\
$K{=}768$                            & 26.82 & 0.842 & 0.163 & 3.82 & 104.3 \\
\bottomrule
\end{tabular} \\ \addlinespace[10pt]
\begin{tabular}[t]{p{\abllabA} ccc}
\multicolumn{4}{c}{\textbf{(c)} Selection granularity} \\
\toprule
& PSNR$\uparrow$ & SSIM$\uparrow$ & LPIPS$\downarrow$ \\
\midrule
\textbf{1 token (ours)} & \first{26.90} & \first{0.846} & \first{0.159} \\
$2{\times}2$ tokens     & \second{26.85} & \second{0.845} & \first{0.159} \\
$4{\times}4$ tokens     & 26.79 & \second{0.845} & \second{0.160} \\
Whole frame             & 26.76 & 0.844 & 0.161 \\
\bottomrule
\end{tabular}\hspace{1.2em}%
\begin{tabular}[t]{p{\abllabB} ccccc}
\multicolumn{6}{c}{\textbf{(d)} Scout resolution (tokens per frame)} \\
\toprule
& PSNR$\uparrow$ & SSIM$\uparrow$ & LPIPS$\downarrow$ & Mem.$\downarrow$ & Latency$\downarrow$ \\
\midrule
$32^2$ (16)                            & 25.89 & 0.819 & 0.186 & 1.33 & 31.8 \\
{\boldmath$64^2$}\textbf{ (64) (ours)} & \second{26.79} & \second{0.844} & \second{0.160} & 2.04 & 33.3 \\
$128^2$ (256)                          & \first{27.14} & \first{0.853} & \first{0.151} & 9.45 & 149.0 \\
\bottomrule
\end{tabular} \\ \addlinespace[10pt]
{\setlength{\tabcolsep}{5pt}%
\begin{tabular}[t]{lcccc}
\multicolumn{5}{c}{\textbf{(e)} Block-sparse attention (top-$p$): PSNR$\uparrow$} \\
\toprule
& \multicolumn{4}{c}{Inference} \\
\cmidrule(lr){2-5}
Training & Dense & $p{=}0.9$ & {\boldmath$p{=}0.7$}\textbf{ (ours)} & $p{=}0.5$ \\
\midrule
Dense (\textsc{Config} E)            & 26.83 & 24.29 & 23.50 & 22.85 \\
$p{=}0.9$                            & 26.58 & 27.04 & 26.55 & 25.96 \\
{\boldmath$p{=}0.7$}\textbf{ (ours)} & 26.02 & 27.00 & 26.90 & 26.60 \\
$p{=}0.5$                            & 25.70 & 26.84 & 26.93 & 26.82 \\
\midrule
Latency$\downarrow$                  & 79.6 & 39.0 & 33.3 & 30.8 \\
\bottomrule
\end{tabular}}
\end{tabular}%
}
  \vspace{-3mm}
\end{table}

%% file: sec/6_conclusion.tex
\vspace{-2mm}
\section{Conclusion}
We presented ScoutNVS, an online NVS model that makes long contexts useful by knowing where to look.
A low-resolution scout processes every frame and selects the regions each target needs, and a high-resolution model renders the target from only these regions, so its cost per target does not grow with the context.
View dropout removes the copying shortcut and a relative camera encoding frees the scout from the world frame, letting it generalize to trajectories far longer than its training clips.
On sequences of up to 1024 frames, ScoutNVS outperforms online baselines while rendering in near real time and recovers content observed hundreds of frames earlier.
A natural next step is to extend the scout to dynamic scenes, where the regions that a target needs also depend on time.